\RequirePackage[OT1]{fontenc}
\documentclass[english]{article}
\usepackage{float}
\usepackage{graphics} %
\usepackage{epsfig} %
\usepackage{mathptmx} %
\usepackage{times} %
\usepackage{amsmath} %
\usepackage{amssymb}  %
\usepackage{bm}        %
\usepackage{xcolor}
\usepackage{multirow}
\usepackage{array}
\usepackage{geometry}
\usepackage[round]{natbib}
\usepackage{placeins}
\usepackage{amsmath,amssymb}
\usepackage{algorithm}
\usepackage{algpseudocode}
\usepackage{float} %
\usepackage{booktabs}
\usepackage{tabularx}
\usepackage{makecell}
\usepackage{enumitem}
\usepackage{placeins}
\usepackage{titling}
\usepackage{subcaption}
\usepackage{adjustbox}
\usepackage{url}
\usepackage[colorlinks=true,
            linkcolor=blue,
            citecolor=blue,
            urlcolor=blue]{hyperref}
\definecolor{own_pink}{RGB}{217,25,169}
\definecolor{own_blue}{RGB}{0,100,223}

\usepackage{scalerel,stackengine}
\stackMath
\newcommand\reallywidehat[1]{%
\savestack{\tmpbox}{\stretchto{%
  \scaleto{%
    \scalerel*[\widthof{\ensuremath{#1}}]{\kern-.6pt\bigwedge\kern-.6pt}%
    {\rule[-\textheight/2]{1ex}{\textheight}}%
  }{\textheight}%
}{0.5ex}}%
\stackon[1pt]{#1}{\tmpbox}%
}
\newcommand\reallywidecheck[1]{%
\savestack{\tmpbox}{\stretchto{%
  \scaleto{%
    \scalerel*[\widthof{\ensuremath{#1}}]{\kern-.6pt\bigwedge\kern-.6pt}%
    {\rule[-\textheight/2]{1ex}{\textheight}}%
  }{\textheight}%
}{0.5ex}}%
\stackon[1pt]{#1}{\scalebox{-1}{\tmpbox}}%
}

\title{\LARGE \bf
T2S-MPC: Real-Time Online Adaptive Model Predictive Control for
Continuously Changing Dynamics
}
\author{
Zeyu Shen\thanks{Department of Applied Mathematics and Statistics, Johns Hopkins University, MD, USA.}\\
JHU
\and
Shijie Pan\thanks{Department of Electrical and Computer Engineering, Johns Hopkins University, MD, USA.}\\
JHU
\and
Enrique Mallada\protect\footnotemark[2]\\
JHU
\and
Zhuoyuan Wang\thanks{Department of Electrical and Computer Engineering, Carnegie Mellon University, PA, USA.}\\
CMU
\and
Laixi Shi\protect\footnotemark[2]\textsuperscript{\kern0.6em,}\thanks{Corresponding author.}\\
JHU
}

\begin{document}
\maketitle

\begin{abstract}
Robots deployed in the physical world often operate under time-varying dynamics, where evolving disturbances, contact conditions, and system properties can cause persistent model mismatch and degrade closed-loop performance. Learning-based model predictive control (MPC) provides a natural framework for addressing this mismatch, but existing online approaches face challenges in continuously adapting expressive dynamics models while meeting tight computational requirements. We propose two-timescale model predictive control (T2S-MPC), a fully online learning-based MPC framework for real-time control under continuously changing dynamics. T2S-MPC learns a neural residual dynamics model using a two-timescale update scheme: the linear output layer adapts rapidly to recent changes, while the hidden-layer representation is refined more slowly using accumulated deployment data. A time-conditioned dynamics model captures temporal variation over the prediction horizon, while a local linear approximation of the learned residual enables efficient integration with MPC. We evaluate T2S-MPC on quadrotor tracking under time-varying wind and quadruped locomotion under changing environmental conditions, with further hardware validation on a physical quadrotor under dynamically varying wind. Results demonstrate effective online adaptation and real-time closed-loop control under continuously evolving dynamics, outperforming learning-based MPC baselines.
Code and demonstration videos are available at \url{https://github.com/Zeyuu0920/real-time-T2S-MPC}.
\end{abstract}


\section{Introduction}
\label{sec:introduction}

Robots deployed in the physical world often operate under time-varying dynamics.
For instance, aerial robots encounter changing wind fields and aerodynamic
forces~\citep{o2022neural}, legged robots experience varying ground-contact
conditions~\citep{zhou2025adaptivelegged}, and robotic manipulators operate under
changing loads and joint friction~\citep{yan2021tribo}. These continuously evolving dynamic variations lead to model mismatch during deployment, which can severely degrade closed-loop performance and potentially compromise control stability and safety~\citep{hewing2020learning}.

To address such model mismatch, learning-based model predictive control (MPC) has shown great potential by integrating data-driven learning into dynamics modeling~\citep{ren2022tutorial}. Specifically, learning-based MPC improves the dynamics model using data collected from the system and then uses the learned model to repeatedly solve a finite-horizon constrained optimal control problem, replanning as new state observations become available. Within this framework, substantial prior work has focused on
piecewise-stationary model mismatch, where the unknown dynamics remain stationary within an operating regime and may change only after
occasional regime shifts. System identification is then used to estimate the
unknown dynamics or model parameters from data and incorporate the learned
model into MPC~\citep{hewing2020learning,ren2022tutorial,torrente2021data,chee2022knode}.

However, effective online adaptation for more general time-varying systems,
whose dynamics continually evolve during deployment, remains less explored.
Despite recent progress, existing learning-based MPC methods~\citep{zhou2025simultaneous,bartels2026spatiotemporal,jiahao2023online} still struggle to balance
model expressiveness with the computational efficiency required for real-time adaptation within the MPC
framework, required in applications such as aerial robotics, autonomous driving, and legged locomotion~\citep{salzmann2023real, kabzan2019learning, sun2021online}. Online system-identification methods~\citep{zhou2025simultaneous} rely on predefined and fixed feature
representations, limiting their ability to efficiently represent and adapt to
complex, evolving dynamics. Gaussian-process (GP)-based methods~\citep{bartels2026spatiotemporal}, as nonparametric approaches, become increasingly computationally expensive as data and dimensionality grow, making continual online adaptation challenging within tight real-time MPC budgets.

To address the real-time challenges, we propose two-timescale model predictive control (T2S-MPC), a fully online learning-based
MPC framework that uses a neural network for real-time control under unknown,
continually changing dynamics. Our contributions are threefold:

\begin{itemize}
    \setlength{\itemsep}{0.2em}
    \item
    We propose a fully online two-timescale learning-based MPC scheme that combines fast adaptation of the linear output layer with slower refinement of the hidden-layer features.
    In addition, we use a local linear approximation of the learned residual dynamics to enable real-time MPC computation.

    \item We evaluate T2S-MPC on quadrotor tracking under varying wind conditions and Go2 locomotion under varying payloads and terrain friction. T2S-MPC outperforms the evaluated baselines in overall control performance while meeting all control deadlines.

    \item We also validate our framework on
    a physical Crazyflie quadrotor under time-varying wind disturbances
    generated by PWM-controlled fans, assessing its closed-loop performance
    and real-time deployability.
\end{itemize}

\begin{figure*}[t]
    \centering
    \includegraphics[width=0.8\textwidth]{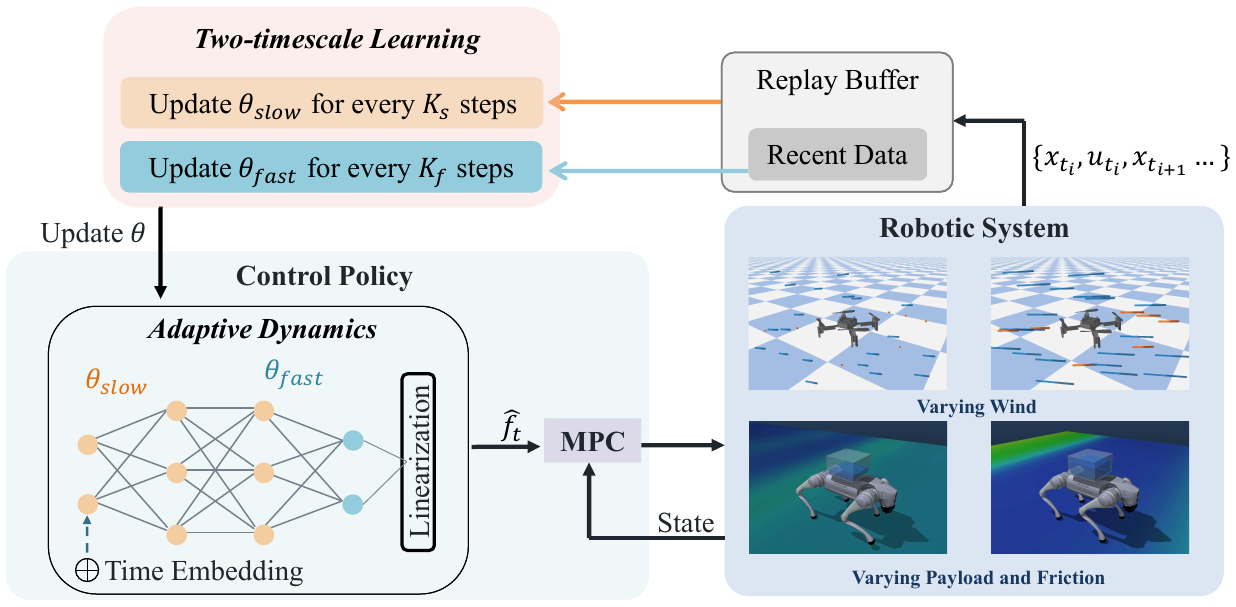}
    \caption{Overview of T2S-MPC. The learning loop updates the neural model at
    two timescales using online data, while the control loop uses the learned
    dynamics for MPC. The right panel shows quadrotor flight under varying wind
    and quadruped locomotion under varying payload and friction.}
    \label{fig:overall_diagram}
\end{figure*}

\section{Related Work}
\label{sec:related_work}

\paragraph{Control of Time-Varying Dynamics}
Adaptive control estimates uncertain model or controller parameters online, but methods for time-varying systems generally assume a known parameterization and bounded variation rate \citep{ioannou1996robust,chen2021adaptive,patil2022adaptive,goel2024composite}. Robust MPC handles uncertainty through predefined uncertainty sets without identifying the realized dynamics, which may produce conservative predictions \citep{hewing2020learning}. Regret-based online control considers unknown time-varying dynamics, but primarily for linear or structured systems under bounded temporal variation \citep{minasyan2021online,gradu2023adaptive}. Our setting instead requires nonlinear dynamics to be learned during deployment and used for constrained multi-step prediction.

\paragraph{Learning Dynamics for MPC}
Learning-based MPC can replace the complete analytical dynamics with a learned model or augment nominal physics with a learned residual \citep{hewing2020learning,ren2022tutorial}. Gaussian process (GP) models learn dynamics corrections and quantify predictive uncertainty, with applications to mobile-robot path tracking, autonomous racing, and quadrotor control \citep{ostafew2016robust,kabzan2019learning,torrente2021data}. GP-based MPC can account for residual uncertainty through chance constraints or confidence bounds for safe exploration \citep{hewing2020cautious,koller2018learning}. Neural models provide another approach to learning residual dynamics for predictive control \citep{chee2022knode,salzmann2023real}. An additional distinction is when learning occurs. Offline methods train a fixed model before deployment and therefore require representative operating conditions to be anticipated in the training data \citep{torrente2021data,chee2022knode,salzmann2023real}. Offline-to-online methods pretrain an initialization or representation on related systems and adapt selected parameters during deployment, but still depend on a predefined task family \citep{richards2021adaptive,o2022neural,yan2024mpc,mei2025fast}. In contrast, T2S-MPC and other fully online methods identify the dynamics solely from data collected during deployment, eliminating the need for task-specific offline training. We discuss these methods in detail in the next subsection.

\paragraph{Online Learning under Time-Varying Dynamics for Real-Time Robotic Systems}
Fully online model-based control has used locally weighted, local-linear, and semi-parametric models whose lightweight updates support fast control but whose representations are fixed in advance \citep{lehnert2013locally,sun2021online,smith2020online}. Online neural dynamics learning permits representation updates but introduces repeated training and model-management costs \citep{jiahao2023online}. Simultaneous system identification and MPC uses random Fourier features for efficient coefficient adaptation and dynamic-regret guarantees, although the sampled feature basis remains fixed during deployment \citep{zhou2025simultaneous}. Spatio-temporal GP-MPC models residual dynamics as a function of state, input, and time with constant-complexity online updates, but its temporal representation is determined by a prescribed kernel and inducing structure \citep{bartels2026spatiotemporal}. Asynchronous deep adaptive control separates fast output adaptation from slower representation learning without using the learned model for predictive optimization \citep{joshi2021asynchronous}. T2S-MPC combines structured future-time conditioning, fully online two-timescale neural learning, and asynchronous stage-wise model approximation within a fixed-structure real-time MPC pipeline.

\section{Problem Formulation}

\label{sec:problem_formulation}
In this paper, we study robotic systems that use model predictive control (MPC) to optimize closed-loop control performance during online deployment. The MPC framework consists of two key components: estimating the system dynamics from data and prior knowledge; and using the estimated dynamics within MPC to plan and execute control actions. Specifically, we consider a time-varying nonlinear robotic system governed by continuous-time dynamics:
\begin{equation}
\dot{\mathbf{x}}(t)=f_t\bigl(\mathbf{x}(t),\mathbf{u}(t)\bigr),
\label{eq:continuous_dynamics}
\end{equation}
where $\mathbf{x}(t)\in\mathbb{R}^n$ is the state and
$\mathbf{u}(t)\in\mathbb{R}^m$ is the control input.
Many such dynamics can be decomposed as the sum of a time-invariant nominal model and an unknown time-varying residual model~\citep{mei2025fast,saveriano2017data}:
\begin{equation}
\begin{aligned}
f_t\bigl(\mathbf{x}(t),\mathbf{u}(t)\bigr) = f\bigl(\mathbf{x}(t),\mathbf{u}(t)\bigr)
+\mathbf{r}_t\bigl(\mathbf{x}(t),\mathbf{u}(t)\bigr),
\end{aligned}
\label{eq:model-decomposition}
\end{equation}
where  $f:\mathbb{R}^n\times\mathbb{R}^m\rightarrow\mathbb{R}^n$ is the
known nominal dynamics, and
$\mathbf{r}_t:\mathbb{R}^n\times\mathbb{R}^m\rightarrow\mathbb{R}^n$
describes the discrepancy between the nominal and true state derivatives.
Time-varying dynamics commonly arise in practice due to external disturbances
and dynamic model misspecification.

\section{Method}
\label{sec:method}

Neural networks provide flexible function approximations for nonlinear
dynamical systems~\citep{ren2022tutorial}. Building on the online adaptive
neural MPC framework of Mei et al.~\citeyearpar{mei2025fast}, we use a neural network
to learn the unknown time-varying residual dynamics from streaming observations
and combine it with the nominal model for predictive control. Our approach
incorporates time information into the residual model and uses two-timescale
online learning to balance rapid adaptation with stable learning. The learned
model is incorporated into MPC through a real-time implementation.

\subsection{Residual Modeling}
\label{sec:residual-learning}

MPC requires a predictive dynamics model, whereas the time-varying system
dynamics $f_t$ in~\eqref{eq:model-decomposition} are only partially known.
We parameterize the unknown residual dynamics using a neural model
\[
\hat{\mathbf{r}}_\theta:
\mathbb{R}^n\times\mathbb{R}^m\times\mathbb{R}^{2d}
\rightarrow\mathbb{R}^n,
\]
where $\theta$ denotes the network parameters. The model receives the state,
control input, and a $2d$-dimensional time embedding $\psi(t)$ (see
Section~\ref{sec:time-embedding}). Combining the neural residual
with the nominal model gives an approximation of the true dynamics:
\begin{equation}
\begin{aligned}
\hat f_t\bigl(\mathbf{x}(t),\mathbf{u}(t)\bigr)
={}&f\bigl(\mathbf{x}(t),\mathbf{u}(t)\bigr)+\hat{\mathbf{r}}_\theta\bigl(\mathbf{x}(t),\mathbf{u}(t),\psi(t)\bigr).
\end{aligned}
\label{eq:predictive_dynamics}
\end{equation}

\subsection{Time Embedding}
\label{sec:time-embedding}

Under continually changing dynamics, similar states and inputs can produce
different transitions at different times. To support accurate prediction, we
seek a representation that provides information about absolute sequence
positions and supports reasoning about relative positions. We therefore
introduce a structured representation of time into the residual model.

Inspired by Transformer positional encoding~\citep{vaswani2017attention}, we
define a time-embedding function
$\psi:\mathbb{R}_{\geq0}\rightarrow\mathbb{R}^{2d}$ that maps time $t$ to a
$2d$-dimensional vector, where $d$ is a positive integer denoting the number
of frequencies. An example would be:
\begin{equation}
\begin{aligned}
\psi(t)=\big[
&\sin(\omega_1t),\ldots,\sin(\omega_dt),\\
&\cos(\omega_1t),\ldots,\cos(\omega_dt)
\big]^\top,
\end{aligned}
\label{eq:time_embedding}
\end{equation}
where the angular frequencies are defined as
\begin{equation}
\omega_q=\frac{\pi}{q},
\qquad q=1,\ldots,d.
\label{eq:time_frequencies}
\end{equation}
The time embedding $\psi(t)$ is concatenated with the state and control
input to form the augmented input
$[\mathbf{x}(t)^{\top},\mathbf{u}(t)^{\top},\psi(t)^{\top}]^{\top}$
to the residual model. The framework allows alternative time representations.

\subsection{Two-Timescale Online Learning}
\label{sec:time_learning}

To enable both rapid adaptation and stable learning, we adopt a two-timescale
online learning scheme. We partition the network parameters into two disjoint
groups, $\theta=(\theta_f,\theta_s)$, where $\theta_f$ denotes the \textit{fast-timescale} linear output-layer
parameters and $\theta_s$ denotes the \textit{slow-timescale} hidden-layer parameters. The hidden
layers learn a feature representation of the residual dynamics, while the linear output layer combines these features to produce the residual prediction.
When the learned features remain informative under changing dynamics, adapting
their output combination can accommodate recent changes without requiring
frequent updates to the entire representation.

This motivates two types of updates: fast updates to the output layer using
recent observations, and slow updates to the hidden layers using a broader
history of deployment data. Both minimize the residual prediction loss.

As the system is deployed online, a streaming sequence of data samples becomes
available at sampling times $t_i=i\Delta t_c$, where $\Delta t_c>0$ is the
control sampling interval. Let $\mathbf{x}_{t_i}$ denote the state measurement
at $t_i$ and $\mathbf{u}_{t_i}$ the applied control input. Each transition is
represented by $(\mathbf{x}_{t_i},\mathbf{u}_{t_i},\mathbf{x}_{t_{i+1}})$ and
becomes available after the next-state measurement is received. We collect
the completed transitions in the online dataset $\mathcal{D}_{t_i}$, which
contains the samples available at $t_i$.

For each observed transition, we construct a residual training target from
the consecutive states and the nominal dynamics:
\begin{equation}
\tilde{\mathbf{r}}_{t_i}
=\frac{\mathbf{x}_{t_{i+1}}-\mathbf{x}_{t_i}}{\Delta t_c}
-f(\mathbf{x}_{t_i},\mathbf{u}_{t_i}).
\label{eq:residual_target}
\end{equation}
The neural residual model is trained using these targets.
For a minibatch $\mathcal{B}\subseteq\mathcal{D}_{t_i}$, the loss is
\begin{equation}
\mathcal{L}(\mathcal{B};\theta)
=\frac{1}{|\mathcal{B}|}\sum_{\mathcal{B}}
\left\|
\tilde{\mathbf{r}}_{t_i}
-\hat{\mathbf{r}}_\theta(\mathbf{x}_{t_i},\mathbf{u}_{t_i},\psi(t_i))
\right\|_2^2.
\label{eq:loss}
\end{equation}

Every $K_f$ control steps, the linear output-layer parameters are updated
with learning rate $\eta_f$ using a batch of the latest samples, denoted by
$\mathcal{B}_f$:
\begin{equation}
\theta_f\leftarrow\theta_f-\eta_f\nabla_{\theta_f}\mathcal{L}(\mathcal{B}_f;\theta).
\label{eq:fast_update}
\end{equation}
The hidden-layer parameters $\theta_s$ are frozen during these updates.

Every $K_s>K_f$ control steps, the hidden-layer parameters are updated with
learning rate $\eta_s$ using a batch of samples drawn from
$\mathcal{D}_{t_i}$, denoted by $\mathcal{B}_s$:
\begin{equation}
\theta_s\leftarrow\theta_s-\eta_s\nabla_{\theta_s}\mathcal{L}(\mathcal{B}_s;\theta).
\label{eq:slow_update}
\end{equation}
The output-layer parameters $\theta_f$ are frozen during these updates.

\subsection{T2S-MPC}
\label{sec:mpc_integration}

At control time $t_i$, we formulate the MPC problem using
the latest state measurement $\mathbf{x}_{t_i}$. The prediction horizon has
duration $t_p>0$ and is divided into $N$ intervals of length
$\delta t=t_p/N$. The $k$-th prediction interval, referred to as stage $k$,
starts at $t_i+k\delta t$.

To incorporate the learned continuous-time dynamics $\hat f_t$ into the MPC
framework, we discretize them through numerical integration:
\begin{equation}
\mathbf{x}_{k+1|t_i}
=\Phi\!\left(
\mathbf{x}_{k|t_i},\mathbf{u}_{k|t_i},
\hat f_{t_i+k\delta t},\delta t
\right).
\label{eq:discrete_prediction}
\end{equation}
Here, \(\mathbf{x}_{k|t_i}\) and \(\mathbf{u}_{k|t_i}\) denote the predicted
state and planned control input at prediction time, respectively; that is,
\(\mathbf{x}_{k|t_i}:=\mathbf{x}(t_i+k\delta t)\), and analogously for
\(\mathbf{u}_{k|t_i}\).
The numerical integration map $\Phi$ uses the
learned dynamics to propagate $\mathbf{x}_{k|t_i}$ over the interval
$\delta t$ under the planned input $\mathbf{u}_{k|t_i}$. At each MPC prediction node, the learned dynamics in~\eqref{eq:predictive_dynamics} are evaluated as
\begin{equation}
\begin{aligned}
&\hat f_{t_i+k\delta t}(\mathbf{x}_{k|t_i},\mathbf{u}_{k|t_i})\\
&\quad=f(\mathbf{x}_{k|t_i},\mathbf{u}_{k|t_i})
+\hat{\mathbf{r}}_\theta(\mathbf{x}_{k|t_i},\mathbf{u}_{k|t_i},\psi_{k|t_i}).
\end{aligned}
\label{eq:stage_learned_dynamics}
\end{equation}
Following the same indexing convention as \(\mathbf{x}_{k|t_i}\) and
\(\mathbf{u}_{k|t_i}\), we define \(\psi_{k|t_i}=\psi(t_i+k\delta t)\) as the
time embedding at the corresponding prediction time. The parameters of
\(\hat f\) are learned from data available up to \(t_i\) and fixed over the
prediction horizon, with future time dependence captured solely by time
embedding \(\psi_{k|t_i}\).

Using direct multiple shooting~\citep{bock1984multiple}, we introduce the
states at the shooting nodes as independent optimization variables and
formulate the following nonlinear program:
\begin{subequations}\label{eq:mpc_discrete}
\begin{align}
\min_{\substack{\mathbf{x}_{0:N|t_i}\\\mathbf{u}_{0:N-1|t_i}}}\quad
&\begin{aligned}[t]
&\sum_{k=0}^{N-1}
\ell_{t_i}(\mathbf{x}_{k|t_i},\mathbf{u}_{k|t_i},t_i+k\delta t)\\
&\quad +m(\mathbf{x}_{N|t_i},t_i+t_p)
\end{aligned}
\label{eq:mpc_objective}\\
\text{subject to}\quad
&\mathbf{x}_{0|t_i}=\mathbf{x}_{t_i},
\label{eq:mpc_initial_state}\\
&\mathbf{x}_{k+1|t_i}-\Phi\!\left(
\mathbf{x}_{k|t_i},\mathbf{u}_{k|t_i},
\hat f_{t_i+k\delta t},\delta t\right)=\mathbf{0},
\label{eq:mpc_dynamics}\\
&\mathbf{c}(\mathbf{x}_{k|t_i},\mathbf{u}_{k|t_i})\leq\mathbf{0},
\label{eq:mpc_constraints}
\end{align}
\end{subequations}
where $\ell_{t_i}$ is the stage cost used at control time $t_i$, $m$
is the terminal cost, and $\mathbf{c}$ represents state and input constraints.
The dynamics and state--input constraints in~\eqref{eq:mpc_dynamics} and~\eqref{eq:mpc_constraints} hold for $k=0,\ldots,N-1$.
The first optimized input $\mathbf{u}_{0|t_i}^{\star}$ is applied before replanning at $t_{i+1}$.

The complete T2S-MPC algorithm is presented in
Algorithm~\ref{alg:online_adaptive_mpc}.

\subsection{Real-Time Implementation of T2S-MPC}
\label{sec:realtime_implementation}

Evaluating the dynamics constraints in~\eqref{eq:mpc_dynamics} requires repeated
evaluations of the neural network output during numerical integration, which
can be computationally expensive. Meanwhile, synchronous training can delay
the next control decision. To meet real-time control requirements, we design an
implementation that combines stage-wise residual linearization with
asynchronous execution of learning and control.

\paragraph{Stage-wise neural residual linearization}
Building on the local neural-model approximation used in real-time neural
MPC~\citep{salzmann2023real}, we linearize the residual model with respect to
the state and input at each prediction stage. Let
$(\bar{\mathbf{x}}_{k|t_i},\bar{\mathbf{u}}_{k|t_i})$ denote the expansion
point from the current shooting iterate. The local approximation is
\begin{equation}
\begin{aligned}
&\hat{\mathbf{r}}^{\mathrm{lin}}_{k|t_i}(\mathbf{x},\mathbf{u})=\hat{\mathbf{r}}_{\theta}
(\bar{\mathbf{x}}_{k|t_i},\bar{\mathbf{u}}_{k|t_i},\psi_{k|t_i})+\mathbf{J}_{k|t_i}
\begin{bmatrix}
\mathbf{x}-\bar{\mathbf{x}}_{k|t_i}\\
\mathbf{u}-\bar{\mathbf{u}}_{k|t_i}
\end{bmatrix},\\[3pt]
&\mathbf{J}_{k|t_i}
=\left.
\frac{\partial\hat{\mathbf{r}}_{\theta}
(\mathbf{x},\mathbf{u},\psi_{k|t_i})}
{\partial(\mathbf{x},\mathbf{u})}
\right|_{\substack{\mathbf{x}=\bar{\mathbf{x}}_{k|t_i}\\
\mathbf{u}=\bar{\mathbf{u}}_{k|t_i}}}.
\end{aligned}
\label{eq:realtime_residual}
\end{equation}
Within each MPC planning interval, numerical integration uses the corresponding
local approximation in place of the full neural residual model's output to
evaluate the dynamics constraints in~\eqref{eq:mpc_dynamics}.
We construct this parameterized approximation using
the real-time interface of L4CasADi~\citep{salzmann2024learning} and supply the
expansion points, residual values, and Jacobians to acados as stage-wise
numerical parameters to solve the MPC problem in~\eqref{eq:mpc_discrete}.

\paragraph{Asynchronous execution for learning and control loops}
The controller and background trainer maintain separate copies of the neural
network. The trainer performs fast and slow updates according to their
respective schedules, while MPC continues to use the current control model
without waiting for training to finish. Once training is complete, the updated
model replaces the controller's model between two consecutive MPC solves.
We provide implementation details and illustrations in Appendix~\ref{app:implementation_async}.

\begin{algorithm}[t]
\caption{T2S-MPC}
\label{alg:online_adaptive_mpc}
\begin{algorithmic}[1]
\State \textbf{Initialize:} Neural parameters $\theta$, replay buffer
$\mathcal{D}=\{\}$, initial state measurement $\mathbf{x}_{t_0}$,
control sampling period $\Delta t_c$, control steps $K$,
update periods $(K_f,K_s)$, learning rates $(\eta_f,\eta_s)$,
and batch sizes $(B_f,B_s)$
\For{$t_i=0,\Delta t_c,\ldots,(K-1)\Delta t_c$}
    \State Compute the learned dynamics
    in~\eqref{eq:stage_learned_dynamics}.
    \State Solve the MPC problem~\eqref{eq:mpc_discrete}.
    \State Apply $\mathbf{u}_{0|t_i}^{\star}$ to the system and observe $\mathbf{x}_{t_{i+1}}$.
    \State Construct the residual target using~\eqref{eq:residual_target} and
    add the transition
    $(\mathbf{x}_{t_i},\mathbf{u}_{0|t_i}^{\star},\mathbf{x}_{t_{i+1}})$
    to $\mathcal{D}$
    \Statex \hspace{\algorithmicindent} // Two-timescale learning
    \If{$(i+1)\bmod K_f=0$}
        \State Get $\mathcal{B}_f$ from the latest $B_f$ samples
        \State Compute the loss using~\eqref{eq:loss} and update
        $\theta_f$ using~\eqref{eq:fast_update}, with
        $\theta_s$ frozen
    \EndIf
    \If{$(i+1)\bmod K_s=0$}
        \State Draw $B_s$ samples from $\mathcal{D}$ to form $\mathcal{B}_s$
        \State Compute the loss using~\eqref{eq:loss} and update
        $\theta_s$ using~\eqref{eq:slow_update}, with
        $\theta_f$ frozen
    \EndIf
\EndFor
\end{algorithmic}
\end{algorithm}

\section{Experiments and Evaluation}
\label{sec:simulations}

We evaluate T2S-MPC on two simulated robotic systems and a real-world quadrotor platform: a quadrotor in PyBullet under increasing mean wind speed and turbulence intensity, a Unitree Go2 in MuJoCo under continuously varying payload and terrain conditions, and a physical quadrotor under time-varying wind disturbances.
Asynchronous execution, the time-embedding ablation study, simulation benchmarks, observation and actuator models, and controller implementations are detailed in Appendices~\ref{app:implementation_async}--\ref{app:implementation}.

\begin{figure*}[t]
    \centering
    \begin{subfigure}[t]{0.32\textwidth}
        \centering
        \includegraphics[width=\linewidth]{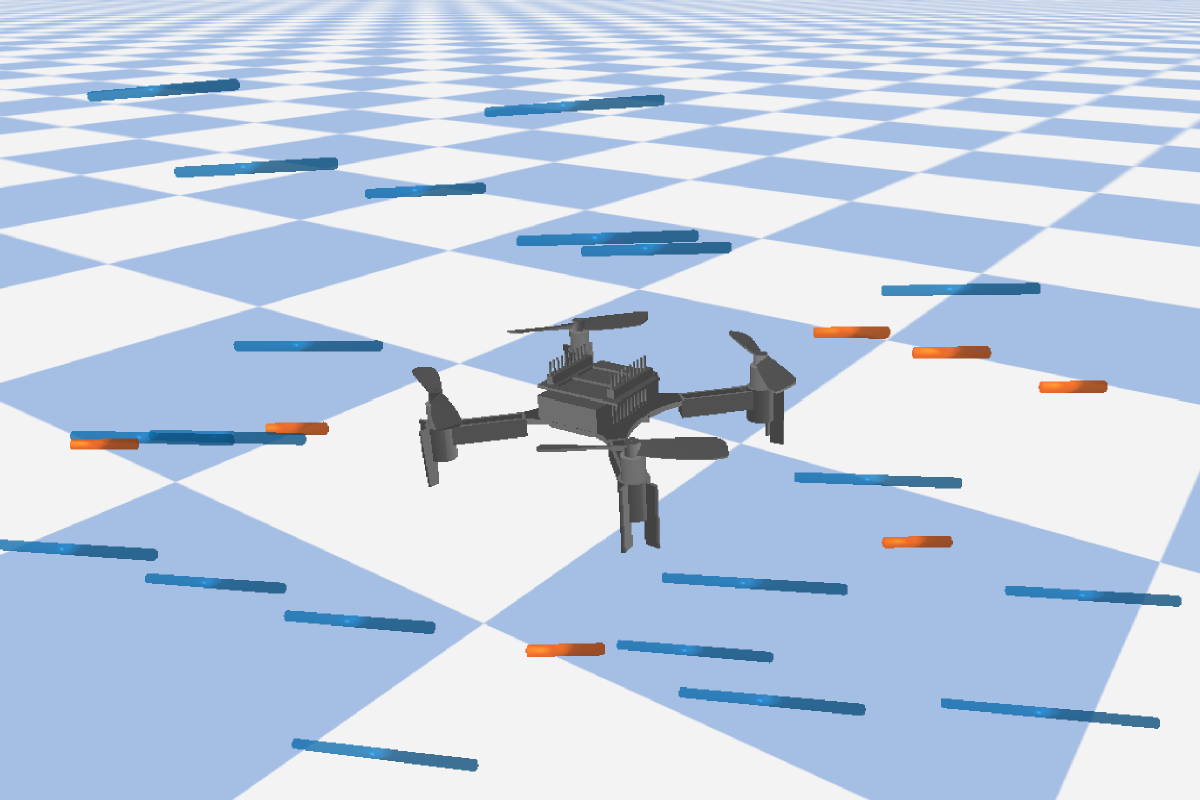}
        \caption{Mean Wind Speed Increase}
    \end{subfigure}
    \hfill
    \begin{subfigure}[t]{0.32\textwidth}
        \centering
        \includegraphics[width=\linewidth]{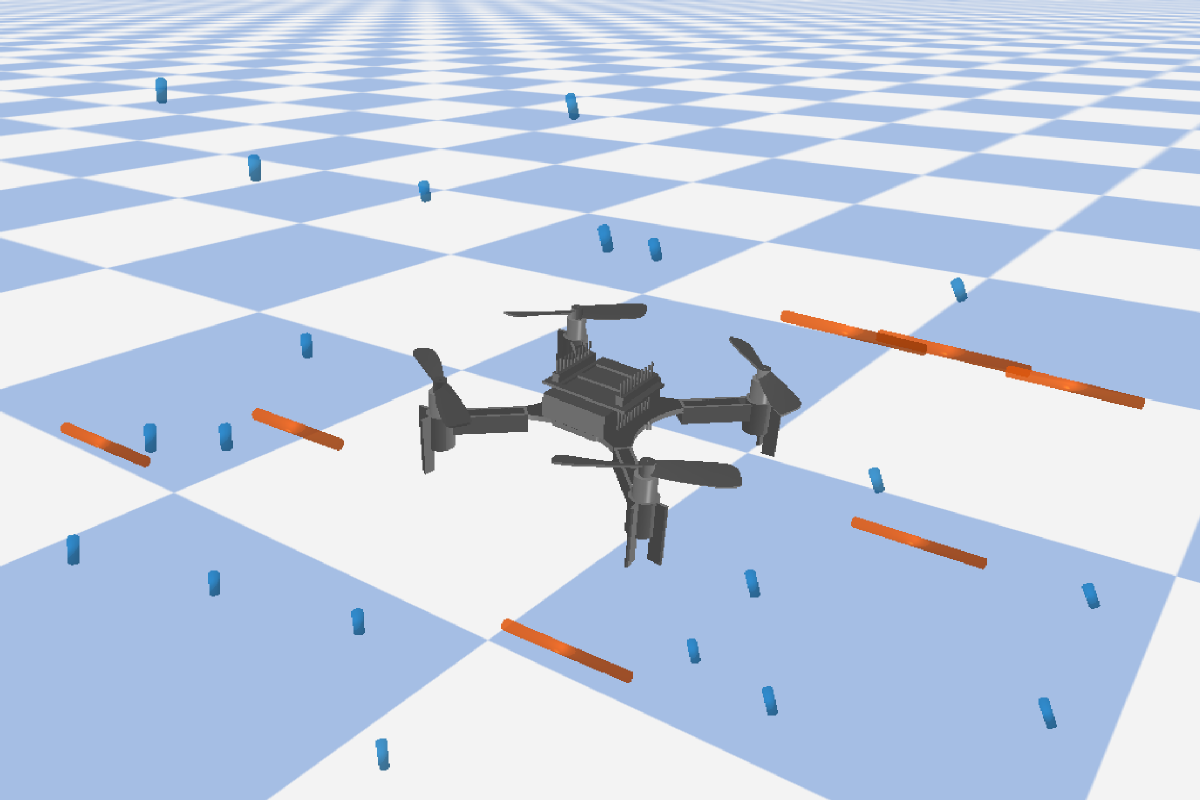}
        \caption{Turbulence-Intensity Increase}
    \end{subfigure}
    \hfill
    \begin{subfigure}[t]{0.32\textwidth}
        \centering
        \includegraphics[width=\linewidth]{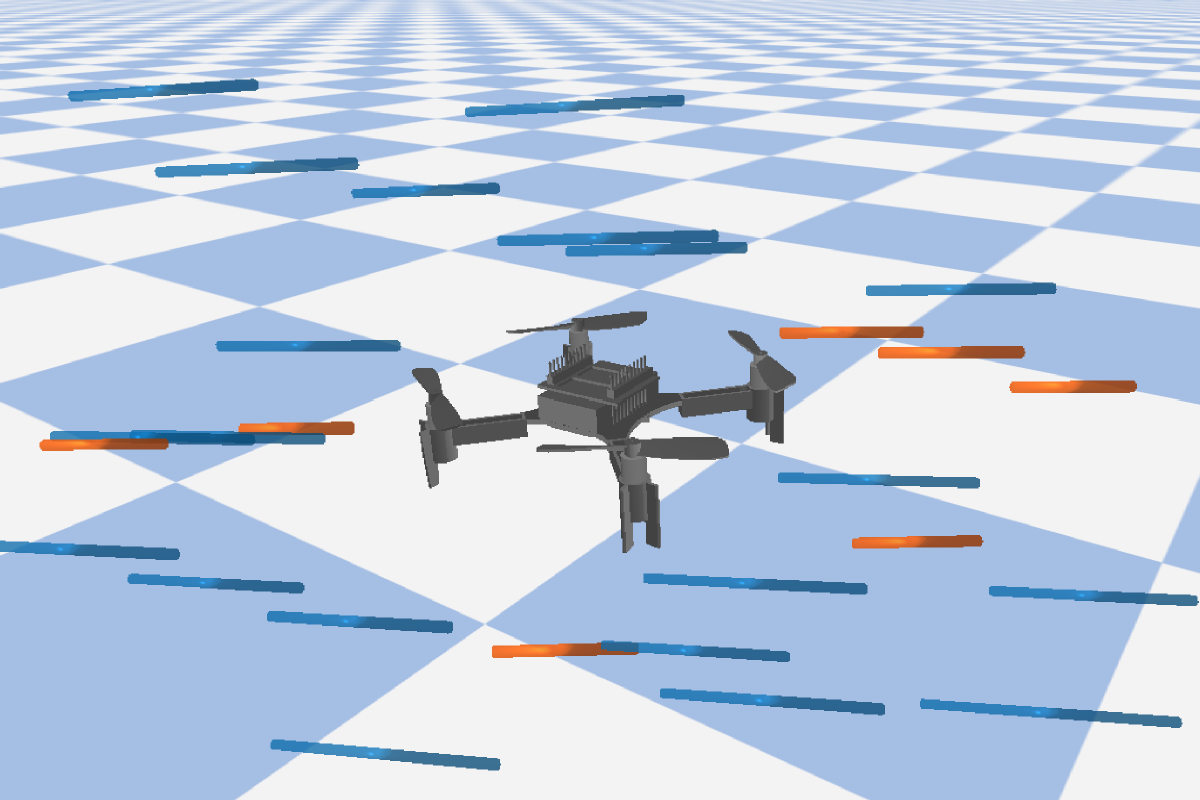}
        \caption{Combined}
    \end{subfigure}
    \caption{Quadrotor simulation scenarios: (a) Mean Wind Speed Increase,
    (b) Turbulence-Intensity Increase, and (c) Combined. Blue and orange streaks
    illustrate the total wind velocity and turbulent fluctuations, respectively.}
    \label{fig:quadrotor_wind_scenarios}
\end{figure*}

\subsection{Quadrotor}
\label{sec:quadrotor_simulations}

\paragraph{System and control task}
We use the full three-dimensional Crazyflie quadrotor model provided by
safe-control-gym~\citep{yuan2022safe}. Physics simulation is performed using
PyBullet~\citep{coumans2016pybullet}. The 12-dimensional rigid-body state and
four-dimensional control input are
\begin{equation}
\begin{aligned}
\mathbf{x}_{\mathrm{rb}}
&=[x,v_x,y,v_y,z,v_z,\phi,\theta,\psi,p,q,r]^\top,\\
\mathbf{u}&=[u_1,u_2,u_3,u_4]^\top,
\end{aligned}
\label{eq:quadrotor_3d_state_input}
\end{equation}
where $(x,y,z)$ and $(v_x,v_y,v_z)$ denote the position and linear velocity in
the world frame, respectively, $(\phi,\theta,\psi)$ are ZYX Euler angles,
$(p,q,r)$ are body-frame angular velocities, and $u_i$ is the commanded thrust
of rotor $i$. All controllers augment the
rigid-body state with four motor states to account for first-order motor
response, yielding a common 16-dimensional MPC state.

The quadrotor tracks a horizontal circle of radius $1\mkern2mu\mathrm{m}$ at
an altitude of $1\mkern2mu\mathrm{m}$, with a period of $8\mkern2mu\mathrm{s}$,
over a $20\mkern2mu\mathrm{s}$ trial. The corresponding state references are
constructed from the trajectory using the quadrotor flatness
mapping~\citep{mellinger2011minimum}, with zero desired yaw, and evaluated
throughout the prediction horizon.

\paragraph{Benchmark Design}
The simulation and MPC run at $500$ and $50\mkern2mu\mathrm{Hz}$,
respectively. The plant includes motor lag ($25\mkern2mu\mathrm{ms}$), thrust
saturation, motor-gain mismatch ($\pm5\mkern2mu\mathrm{\%}$), and relative
thrust noise (standard deviation $1\mkern2mu\mathrm{\%}$). State estimates
have a $20\mkern2mu\mathrm{ms}$ delay, with per-axis noise standard deviations of
$0.01\mkern2mu\mathrm{m}$, $0.02\mkern2mu\mathrm{m/s}$,
$0.01\mkern2mu\mathrm{rad}$, and $0.02\mkern2mu\mathrm{rad/s}$ for position,
velocity, attitude, and body rate, respectively.

Wind disturbances combine mean airflow with Dryden
turbulence~\citep{madden2018dryden}. The initial mean velocity and
turbulence-intensity scales are $(0.75,0.20,0.10)\mkern2mu\mathrm{m/s}$ and
$(0.175,0.125,0.075)\mkern2mu\mathrm{m/s}$, respectively, along the world-frame
$(x,y,z)$ axes. We consider three scenarios---\emph{Mean Wind Speed Increase},
\emph{Turbulence-Intensity Increase}, and \emph{Combined}---in which the mean
wind velocity, turbulence intensity, or both increase over time, as illustrated
in Fig.~\ref{fig:quadrotor_wind_scenarios}.

\paragraph{Baselines and implementation}
We compare T2S-MPC with Nominal MPC, SSI-MPC~\citep{zhou2025simultaneous}, and
STGP-MPC~\citep{bartels2026spatiotemporal}. All controllers use the same system
model, cost, reference trajectory, and a prediction horizon of
$1\mkern2mu\mathrm{s}$. Nominal MPC uses the nominal dynamics alone, while the
three learning-based controllers estimate residuals in the three translational
and three angular acceleration channels. All four controllers solve their
MPC problems using SQP-RTI with HPIPM.

SSI-MPC uses 50 fixed random Fourier features, following the implementation
of \citet{zhou2025adaptivelegged}. For STGP-MPC, we use the l4acados
implementation of \citet{bartels2026spatiotemporal} with 80 spatial inducing
points, matching the count in their racing experiments.
T2S-MPC uses two 64-unit ReLU hidden layers, a linear output layer, and
a 16-dimensional time embedding. Its replay buffer contains 50 recent FIFO
samples and 50 historical reservoir samples. Fast updates run every two control
steps for five epochs using the four newest samples; slow updates run every
50 steps for 20 epochs using 32 samples from each buffer partition. Both
parameter groups use Adam~\citep{kingma2015adam} with learning rate $10^{-3}$.

\paragraph{Evaluation protocol}
Each controller is evaluated using ten random seeds for each scenario.
Position error is measured as the Euclidean distance between the true
simulated position and the reference position, and attitude error as the
smallest rotation angle between the true simulated orientation and the
reference orientation. For each seed, both metrics
are averaged over the $20\mkern2mu\mathrm{s}$ trajectory. We report their mean and sample
standard deviation across the ten seeds. We also report the mean and maximum
end-to-end control computation time and the number of control-deadline misses.

\begin{table*}[t]
\centering
\caption{Quadrotor tracking performance under wind variations (10 seeds per scenario).
Best and second-best mean errors and mean/maximum computation times
(lower is better) are shown in bold and underlined,
respectively.}
\label{tab:quadrotor_3d_results}
\normalsize
\setlength{\tabcolsep}{5pt}
\resizebox{\textwidth}{!}{%
\begin{tabular}{llcccc}
\toprule
Scenario & Controller
& \makecell{Position error [$\mathrm{cm}$]\\(mean $\pm$ SD)}
& \makecell{Attitude error [$\mathrm{deg}$]\\(mean $\pm$ SD)}
& \makecell{End-to-end computation [$\mathrm{ms}$]\\(mean/max)}
& \makecell{Control-deadline\\misses ($>20\mkern2mu\mathrm{ms}$)} \\
\midrule
\multirow{4}{*}{\makecell[l]{Mean Wind Speed\\Increase}}
& Nominal MPC & $7.79 \pm 3.14$ & $3.99 \pm 1.40$ & $\mathbf{4.20}/\mathbf{9.46}$ & $0$ \\
& SSI-MPC  & $\underline{3.21} \pm 0.43$ & $\underline{3.52} \pm 0.33$ & $6.03/23.60$ & $1$ \\
& STGP-MPC & $16.38 \pm 2.19$ & $27.06 \pm 3.42$ & $12.19/28.11$ & $1$ \\
& T2S-MPC (ours) & $\mathbf{2.68} \pm 0.49$ & $\mathbf{2.95} \pm 0.20$ & $\underline{5.47}/\underline{12.22}$ & $0$ \\
\midrule
\multirow{4}{*}{\makecell[l]{Turbulence-Intensity\\Increase}}
& Nominal MPC & $7.22 \pm 2.78$ & $3.89 \pm 1.53$ & $\mathbf{4.14}/\underline{19.58}$ & $0$ \\
& SSI-MPC  & $\underline{3.39} \pm 0.73$ & $\underline{3.48} \pm 0.58$ & $6.09/32.79$ & $3$ \\
& STGP-MPC & $17.13 \pm 2.29$ & $25.84 \pm 4.41$ & $12.20/29.11$ & $2$ \\
& T2S-MPC (ours) & $\mathbf{2.68} \pm 0.46$ & $\mathbf{2.79} \pm 0.20$ & $\underline{5.48}/\mathbf{17.74}$ & $0$ \\
\midrule
\multirow{4}{*}{Combined}
& Nominal MPC & $7.80 \pm 3.03$ & $4.01 \pm 1.40$ & $\mathbf{4.16}/\mathbf{11.06}$ & $0$ \\
& SSI-MPC  & $\underline{3.20} \pm 0.43$ & $\underline{3.49} \pm 0.29$ & $6.00/13.94$ & $0$ \\
& STGP-MPC & $16.55 \pm 2.21$ & $25.82 \pm 4.02$ & $12.18/35.06$ & $6$ \\
& T2S-MPC (ours) & $\mathbf{2.70} \pm 0.47$ & $\mathbf{3.00} \pm 0.21$ & $\underline{5.52}/\underline{12.00}$ & $0$ \\
\bottomrule
\end{tabular}
}
\end{table*}

\paragraph{Results}
As shown in Table~\ref{tab:quadrotor_3d_results}, T2S-MPC outperforms Nominal MPC, SSI-MPC, and STGP-MPC in mean position and attitude errors across all three scenarios. Like Nominal MPC, T2S-MPC maintains low end-to-end control computation time without deadline misses. SSI-MPC improves over Nominal MPC, but its approximation capacity may be limited by its finite set of predefined random Fourier features, whereas T2S-MPC progressively refines its feature representation through slow hidden-layer updates while rapidly adapting its output layer to recent changes. STGP-MPC's prediction accuracy may depend on how well its spatiotemporal kernel and length scales match the evolving dynamics, and its longer computation time can further delay the application of updated control inputs.

\paragraph{Ablation Study}
This ablation study examines the effects of time embedding and update
schedule on T2S-MPC.
We evaluate the closed-loop tracking performance of T2S-MPC with three
different time embedding mechanisms and without time embedding under the
same two-timescale update schedule. We also compare the two-timescale
update rule with a single-timescale rule that updates all network
weights on the fast schedule only.

Each time embedding mechanism concatenates its time
features with the state--control input. The three mechanisms are the
16-dimensional Fourier embedding in Eq.~\eqref{eq:time_embedding},
a polynomial-augmented Fourier embedding that appends normalized time and its
square to the Fourier features, and Time2Vec~\citep{kazemi2019time2vec}, which
learns the frequencies and phases of its sinusoidal features.
Based on the results in Table~\ref{tab:quad_time_tracking}, the choice of
time embedding that minimizes tracking error depends on the wind scenario
and the tracking metric. To illustrate the predictive performance of
different time embedding mechanisms, we plot their predictions alongside
the true dynamics in Fig.~\ref{fig:time_embedding_ablation} of
Appendix~\ref{app:ablation} using the same control input sequence over
the MPC prediction horizon starting at a given time point.

\begin{table}[htbp]
\centering
\caption{Performance of different time embedding mechanisms. Lowest mean errors are shown in bold.}
\label{tab:quad_time_tracking}
\small
\setlength{\tabcolsep}{4pt}
\begin{tabular*}{\linewidth}{@{}l@{\extracolsep{\fill}}cccccc@{}}
\toprule
& \multicolumn{2}{c}{Mean wind increase}
& \multicolumn{2}{c}{Turbulence increase}
& \multicolumn{2}{c}{Combined} \\
\cmidrule(lr){2-3}\cmidrule(lr){4-5}\cmidrule(lr){6-7}
Time embedding & Position & Attitude & Position & Attitude & Position & Attitude \\
\midrule
Without time Embedding & $2.67\pm0.65$ & $2.93\pm0.41$ & $2.46\pm0.43$ & $2.48\pm0.20$ & $2.64\pm0.52$ & $2.95\pm0.41$ \\
Fourier & $2.50\pm0.52$ & $2.77\pm0.34$ & $2.40\pm0.42$ & $2.44\pm0.22$ & $2.77\pm0.68$ & $3.03\pm0.49$ \\
Polynomial-augmented Fourier & $\mathbf{2.43}\pm0.47$ & $\mathbf{2.68}\pm0.23$ & $2.43\pm0.43$ & $\mathbf{2.41}\pm0.23$ & $2.42\pm0.45$ & $\mathbf{2.64}\pm0.24$ \\
Time2Vec & $2.52\pm0.64$ & $2.78\pm0.40$ & $\mathbf{2.37}\pm0.38$ & $2.45\pm0.23$ & $\mathbf{2.39}\pm0.43$ & $2.69\pm0.24$ \\
\bottomrule
\end{tabular*}
\end{table}

The single-timescale rule uses only the most recent samples for each
update, and both methods use the Fourier embedding in Eq.~\eqref{eq:time_embedding}.
The results in Table~\ref{tab:quad_single_scale} support the effectiveness
of the two-timescale mechanism in which fast output-layer updates reweight the
basis functions represented by the hidden layers to fit the observed
residual dynamics, while slow hidden-layer updates revise
the basis itself only at longer intervals.
Without stage-wise neural residual linearization or asynchronous execution
of the learning and control loops, MPC for the dynamics in
Eq.~\eqref{eq:continuous_dynamics} missed the deadline in 84\% of control
cycles with single-timescale updates and 16\% with two-timescale updates.

\begin{table}[htbp]
\centering
\caption{Quadrotor tracking errors under single- and two-timescale updates.
Lowest mean errors are shown in bold.}
\label{tab:quad_single_scale}
\small
\setlength{\tabcolsep}{4pt}
\begin{tabular*}{\linewidth}{@{}l@{\extracolsep{\fill}}cccccc@{}}
\toprule
& \multicolumn{2}{c}{Mean wind increase}
& \multicolumn{2}{c}{Turbulence increase}
& \multicolumn{2}{c}{Combined} \\
\cmidrule(lr){2-3}\cmidrule(lr){4-5}\cmidrule(lr){6-7}
Update rule & Position (cm) & Attitude (deg) & Position (cm) & Attitude (deg) & Position (cm) & Attitude (deg) \\
\midrule
Single-timescale & $3.44\pm1.04$ & $3.96\pm0.94$ & $3.16\pm0.56$ & $3.54\pm0.41$ & $2.91\pm0.47$ & $3.56\pm0.33$ \\
Two-timescale & $\mathbf{2.50}\pm0.52$ & $\mathbf{2.77}\pm0.34$ & $\mathbf{2.40}\pm0.42$ & $\mathbf{2.44}\pm0.22$ & $\mathbf{2.77}\pm0.68$ & $\mathbf{3.03}\pm0.49$ \\
\bottomrule
\end{tabular*}
\end{table}

\FloatBarrier
\subsection{Unitree Go2}
\label{sec:go2_simulations}

\paragraph{System and control task}
We simulate a full-order Unitree Go2 in MuJoCo~\citep{todorov2012mujoco}.
The 12-dimensional rigid-body prediction state and 12-dimensional control
input are
\begin{equation}
\begin{aligned}
\mathbf{x}&=[\mathbf{p}_{W}^{\top},\bm{\eta}^{\top},
\mathbf{v}_{W}^{\top},\bm{\omega}_{B}^{\top}]^{\top},\\
\mathbf{u}&=[\mathbf{f}_{\mathrm{FL},W}^{\top},
\mathbf{f}_{\mathrm{FR},W}^{\top},\mathbf{f}_{\mathrm{RL},W}^{\top},
\mathbf{f}_{\mathrm{RR},W}^{\top}]^{\top},
\end{aligned}
\label{eq:go2_state_input}
\end{equation}
where $\mathbf{p}_{W}$ and $\mathbf{v}_{W}$ denote the world-frame body
position and linear velocity, $\bm{\eta}$ contains the ZYX Euler angles,
$\bm{\omega}_{B}$ is the body-frame angular velocity, and
$\mathbf{f}_{i,W}$ is the desired ground-reaction force at foot $i$.
The robot performs straight-line walking while tracking a forward speed of
$0.5\mkern2mu\mathrm{m/s}$ and a body height of $0.30\mkern2mu\mathrm{m}$ for $60\mkern2mu\mathrm{s}$.

\paragraph{Benchmark Design}
The physics simulation, low-level controller, and MPC run at $1000$, $500$,
and $50\mkern2mu\mathrm{Hz}$, respectively. State-estimate delay and noise
standard deviations follow Section~\ref{sec:quadrotor_simulations}. Joint
actuators include first-order lag ($5\mkern2mu\mathrm{ms}$), torque saturation,
and gain mismatch within $\pm3\mkern2mu\mathrm{\%}$ of the nominal gain.

The robot carries a draining liquid payload on its back, with sloshing
represented by an equivalent mass--spring--damper
model~\citep{abramson1966dynamic}. The total payload mass, including the
container, decreases from $4$ to $2\mkern2mu\mathrm{kg}$ between $5$ and
$45\mkern2mu\mathrm{s}$. We consider flat terrain with fixed or spatially
varying friction~\citep{hu2021friction}. The sliding, torsional, and rolling
friction parameters are $(0.8,0.02\mkern2mu\mathrm{m},0.01\mkern2mu\mathrm{m})$
in the fixed setting and vary within $[0.50,0.80]$,
$[0.015,0.025]\mkern2mu\mathrm{m}$, and $[0.001,0.010]\mkern2mu\mathrm{m}$,
respectively, in the varying setting.

\begin{figure*}[t]
    \centering
    \begin{subfigure}[t]{0.32\textwidth}
        \centering
        \includegraphics[width=\linewidth]{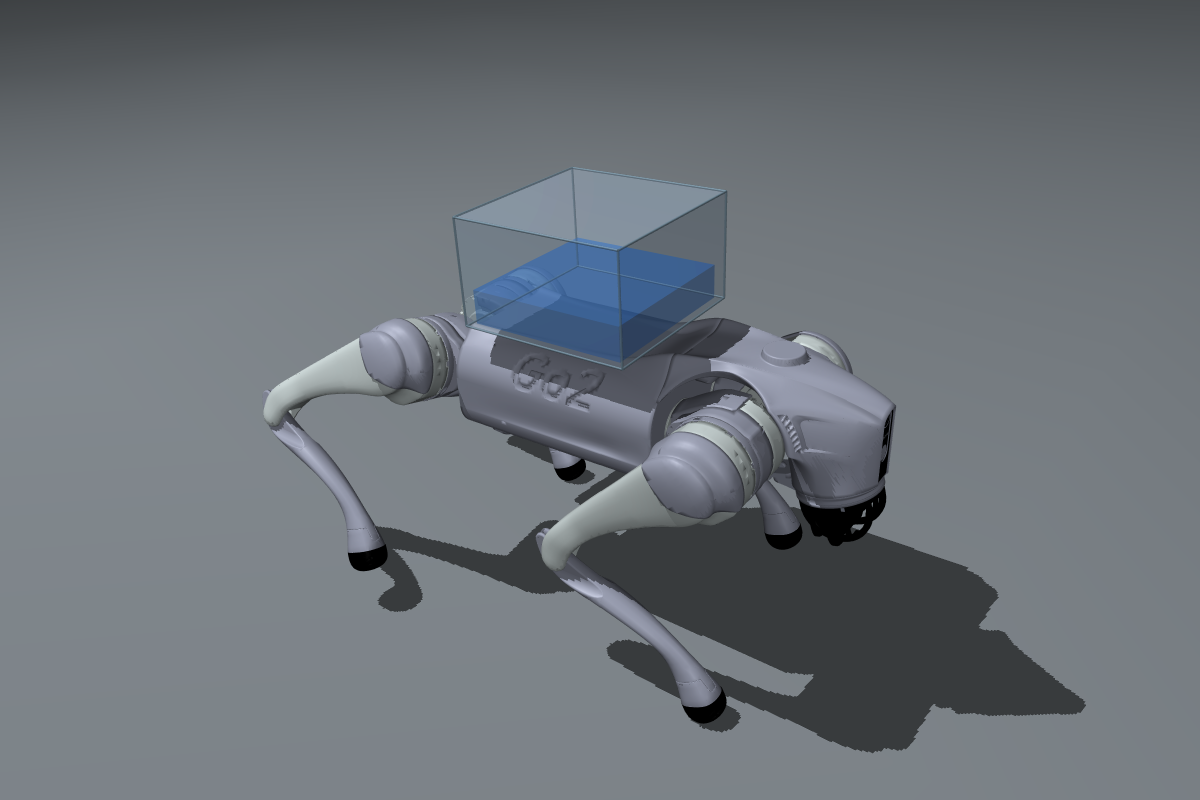}
        \caption{Liquid Drain}
    \end{subfigure}
    \hfill
    \begin{subfigure}[t]{0.32\textwidth}
        \centering
        \includegraphics[width=\linewidth]{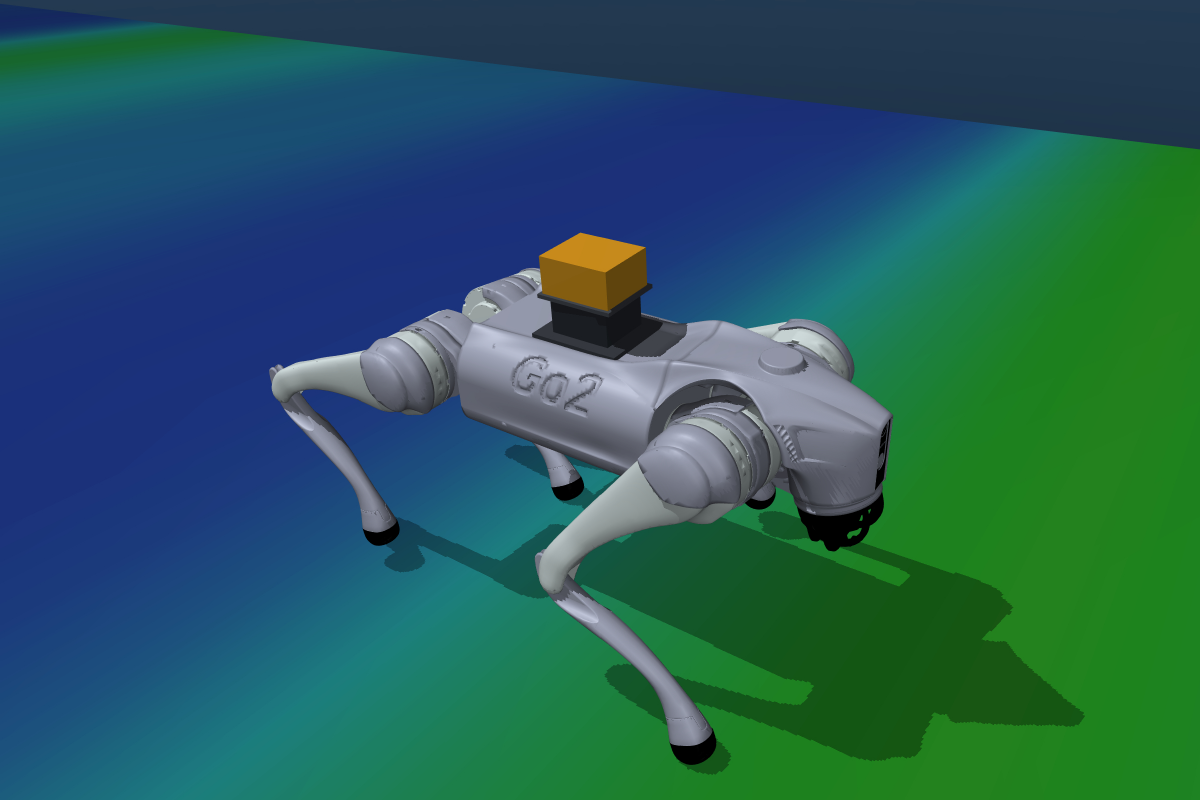}
        \caption{Varying Friction}
    \end{subfigure}
    \hfill
    \begin{subfigure}[t]{0.32\textwidth}
        \centering
        \includegraphics[width=\linewidth]{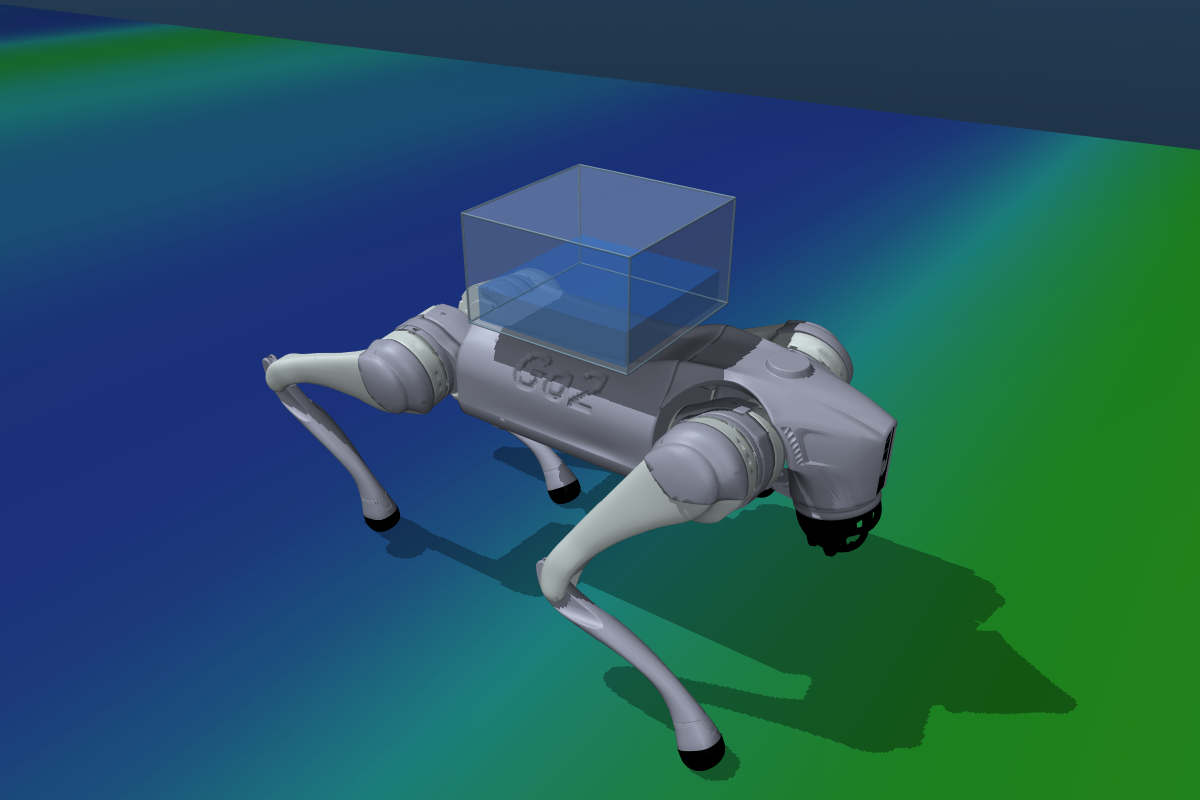}
        \caption{Combined}
    \end{subfigure}
    \caption{Go2 simulation scenarios: (a) Liquid Drain, (b) Varying Friction,
    and (c) Combined. Different ground colors indicate different friction conditions.}
    \label{fig:go2_scenarios}
\end{figure*}

We consider three scenarios: \emph{Liquid Drain}, with a draining payload
on fixed-friction terrain; \emph{Varying Friction}, with a fixed $4\mkern2mu\mathrm{kg}$
payload on varying-friction terrain; and \emph{Combined}, with a draining
payload on varying-friction terrain.
Fig.~\ref{fig:go2_scenarios} illustrates the three scenarios.

\begin{table*}[t]
\centering
\caption{Go2 tracking performance under payload and terrain variations (10 seeds per scenario).
Best and second-best mean errors and mean/maximum computation times
(lower is better) are shown in bold and underlined,
respectively.}
\label{tab:go2_results}
\normalsize
\setlength{\tabcolsep}{5pt}
\resizebox{\textwidth}{!}{%
\begin{tabular}{llccccc}
\toprule
Scenario & Controller & Completion
& \makecell{Velocity RMSE [$\mathrm{cm/s}$]\\(mean $\pm$ SD)}
& \makecell{Height RMSE [$\mathrm{cm}$]\\(mean $\pm$ SD)}
& \makecell{End-to-end\\computation [$\mathrm{ms}$]\\(mean/max)}
& \makecell{Control-deadline\\misses ($>20\mkern2mu\mathrm{ms}$)} \\
\midrule
\multirow{4}{*}{Liquid Drain}
& Nominal MPC & 10/10 & $22.08 \pm 2.25$ & $5.96 \pm 0.32$ & $\mathbf{5.58}/\mathbf{12.96}$ & $0$ \\
& SSI-MPC & 10/10 & $19.96 \pm 0.61$ & $6.23 \pm 0.29$ & $7.84/23.06$ & $1$ \\
& STGP-MPC & 4/10 & $\mathbf{11.95} \pm 2.35$ & $\mathbf{2.17} \pm 0.33$ & $15.85/32.22$ & $66$ \\
& T2S-MPC (ours) & 10/10 & $\underline{13.81} \pm 1.78$ & $\underline{2.29} \pm 0.27$ & $\underline{7.47}/\underline{18.76}$ & $0$ \\
\midrule
\multirow{4}{*}{Varying Friction}
& Nominal MPC & 10/10 & $13.11 \pm 1.96$ & $6.21 \pm 0.38$ & $\mathbf{5.39}/\mathbf{13.14}$ & $0$ \\
& SSI-MPC & 10/10 & $\underline{11.67} \pm 0.42$ & $\underline{6.09} \pm 0.36$ & $\underline{7.44}/\underline{14.49}$ & $0$ \\
& STGP-MPC & 0/10 & --- & --- & $15.85/32.07$ & $51$ \\
& T2S-MPC (ours) & 10/10 & $\mathbf{11.54} \pm 1.39$ & $\mathbf{2.27} \pm 0.21$ & $7.51/14.60$ & $0$ \\
\midrule
\multirow{4}{*}{Combined}
& Nominal MPC & 10/10 & $20.84 \pm 1.87$ & $5.87 \pm 0.30$ & $\mathbf{5.59}/\mathbf{11.87}$ & $0$ \\
& SSI-MPC & 10/10 & $19.00 \pm 0.65$ & $6.24 \pm 0.22$ & $7.85/16.95$ & $0$ \\
& STGP-MPC & 6/10 & $\mathbf{12.35} \pm 3.49$ & $\mathbf{2.23} \pm 0.62$ & $15.83/38.44$ & $107$ \\
& T2S-MPC (ours) & 10/10 & $\underline{13.87} \pm 1.23$ & $\underline{2.39} \pm 0.31$ & $\underline{7.54}/\underline{14.09}$ & $0$ \\
\bottomrule
\end{tabular}%
}
\end{table*}

\paragraph{Baselines and implementation}
We compare T2S-MPC with Nominal MPC, SSI-MPC~\citep{zhou2025simultaneous}, and
STGP-MPC. All controllers use the same system model, cost, reference trajectory,
and a prediction horizon of $0.6\mkern2mu\mathrm{s}$. The learning-based
controllers estimate six-dimensional generalized-force residuals. All four
controllers solve their MPC problems using SQP-RTI with HPIPM. We use the same
number of random Fourier features for SSI-MPC and spatial inducing points for
STGP-MPC as in the quadrotor experiments (Section~\ref{sec:quadrotor_simulations}).
T2S-MPC retains the quadrotor network architecture and replay buffer, with
a 32-dimensional time embedding.
Fast updates run every three control steps for five epochs, and slow updates
run every 50 steps for 20 epochs. The learning rate is set to
$2\times10^{-4}$ for both updates.

\paragraph{Evaluation protocol}
Each controller is evaluated using ten random seeds for each scenario.
Performance is assessed using forward-velocity RMSE, body-height RMSE,
and the number of completed $60\mkern2mu\mathrm{s}$ trials.
The reported RMSE statistics include all ten observed trajectories, truncated
at termination for failed trials; completion is reported separately.
STGP-MPC tracking errors are omitted for Varying Friction, where no trial
completes. Appendix~\ref{app:go2} specifies the aggregation and termination rules. We also report
the mean and maximum end-to-end control computation time and the number
of control-deadline misses.

\paragraph{Results}
As shown in Table~\ref{tab:go2_results}, T2S-MPC achieves lower mean forward-velocity and body-height RMSEs than Nominal MPC and SSI-MPC across all three scenarios, while completing all trials without control-deadline misses. STGP-MPC attains slightly lower tracking errors over the observed trajectories in Liquid Drain and Combined, but experiences frequent trial failures and deadline misses. Maintaining prediction accuracy for STGP-MPC in the higher-dimensional input space may require more inducing points, increasing the computational cost of online learning and inference. This trade-off may contribute to its difficulty in balancing adaptation accuracy and real-time control. In contrast, T2S-MPC combines accurate online adaptation with reliable real-time control.

\subsection{Real-world quadrotor experiment}
We also validate the performance of T2S-MPC (Algorithm \ref{alg:online_adaptive_mpc}) on the physical Crazyflie 2.1+ quadrotor. An experimental space is equipped with two Cooler Master Hyper 212 3DHP Black PWM fans.
\begin{figure}[htb]
    \centering
    \includegraphics[
        width=0.9\linewidth,
        height=0.42\linewidth,
        keepaspectratio
    ]{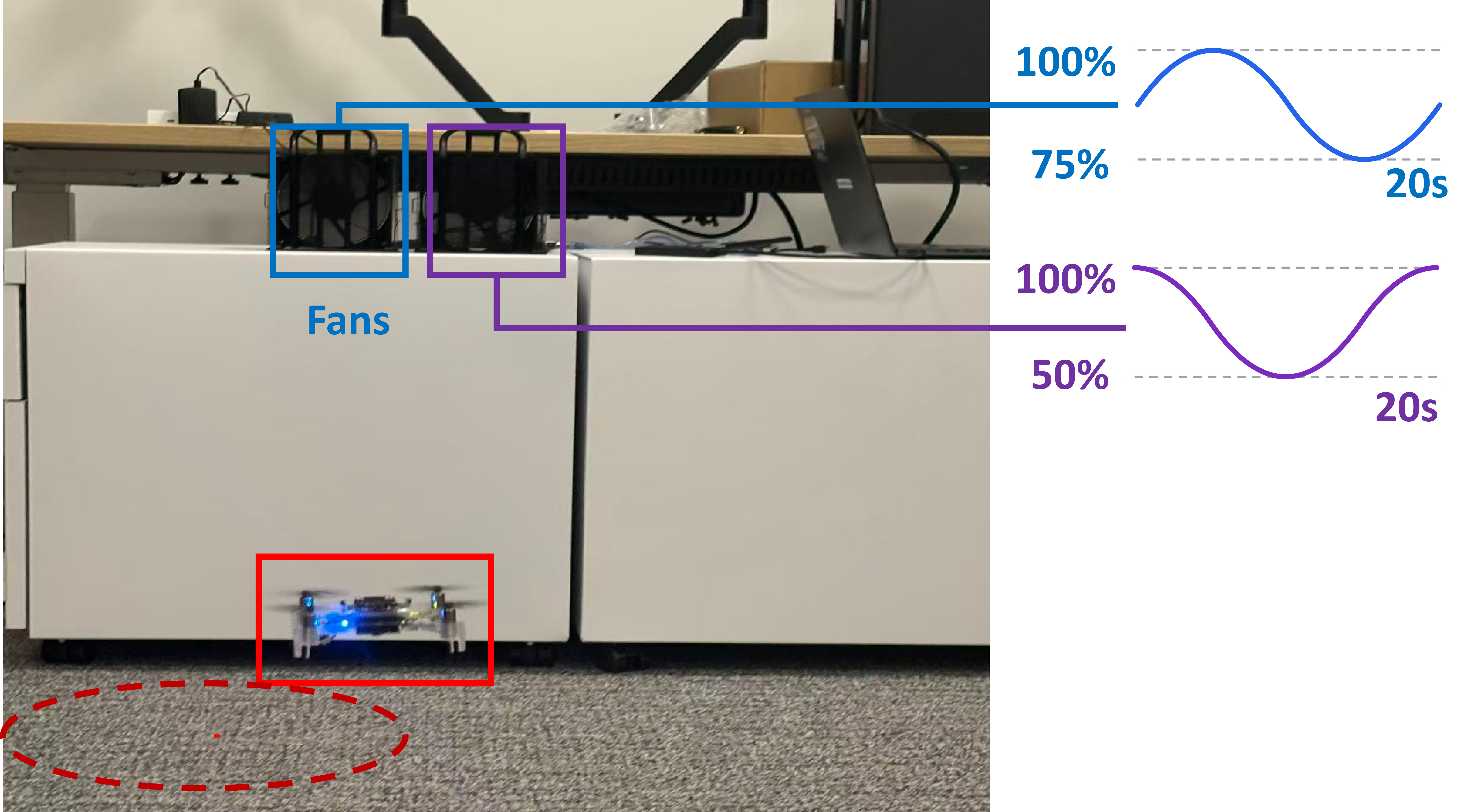}
    \caption{Real-world quadrotor experiment. The {\color{purple}{purple}} and {\color{blue}{blue}} boxes mark the fans and their periodic PWM inputs.
 The {\color{red}{red}} box indicates the quadrotor, while the {\color{red}{red}} dashed circle denotes the reference trajectory.}
    \label{fig:experiment_setup}
\end{figure}
Each fan has a rated maximum free-air flow rate of \(63.1\,\mathrm{CFM}\)
(\(107.2\,\mathrm{m^3/h}\)), while the actual airflow is reduced by the
heat-sink fin stack. Their PWM duty cycles vary periodically: the left fan follows a sinusoidal profile ranging from \(75\%\) to \(100\%\), while the right fan follows a cosine profile ranging from \(50\%\) to \(100\%\). Both profiles have a period of \(20\,\mathrm{s}\). The quadrotor is positioned approximately \(1.63\,\mathrm{m}\) downstream of the two fans and tracks a circular trajectory of radius \(0.2\,\mathrm{m}\) at an angular velocity $30^{\mathrm o}/s$, with a \(3\text{--}4\,\mathrm{ms}\) communication latency.

\begin{table}[t]
    \centering
    \caption{Real-world quadrotor tracking performance.}
    \label{tab:real_world_performance}
    \begin{adjustbox}{max width=\linewidth}
    \begin{tabular}{lccc}
        \toprule
        Controller
        & Error [cm]
        & Max Error [cm]
        &  Comp. Time [ms] \\
        \midrule
        Nominal MPC & 5.25          & 9.29          & \textbf{3.67} \\
        SSI-MPC     & 5.26          & 7.59          & 4.95 \\
        STGP-MPC    & 4.38          & 8.65          & 12.58 \\
        T2S-MPC (ours)     & \textbf{3.67} & \textbf{6.10} & 5.07 \\
        \bottomrule
    \end{tabular}%
    \end{adjustbox}
\end{table}

The real-world experimental results shown in Table~\ref{tab:real_world_performance} further validate the superior performance of T2S-MPC.
Specifically, T2S-MPC outperforms the remaining methods in both average and max position error. Consistent with the simulation results, Nominal MPC exhibits the largest maximum position error because it lacks online dynamics adaptation, while STGP-MPC incurs a substantially higher computational time. Moreover, T2S-MPC achieves considerable improvements in tracking accuracy (a \(30\%\) reduction in mean and a \(20\%\) reduction in maximum position error) while maintaining a computation time comparable to that of SSI-MPC.

\FloatBarrier
\section{Conclusion}
We presented T2S-MPC, a fully online learning-based MPC framework for real-time control under unknown and continuously time-varying dynamics. By combining time-conditioned residual dynamics modeling with two-timescale neural adaptation, T2S-MPC enables rapid response to recent changes while continually refining its learned representation from accumulated deployment data. Stage-wise residual linearization and asynchronous model updates further allow the learned dynamics to be incorporated into MPC with low online computational overhead. Across quadrotor and Go2 simulations and physical quadrotor experiments, T2S-MPC consistently improves tracking performance over the evaluated baselines under continuously changing dynamics. Future work will investigate theoretical guarantees for closed-loop performance and robustness, as well as extensions to safety-critical and partially observed settings.

\bibliographystyle{apalike}
\bibliography{reference}

\clearpage
\appendix
\section{Asynchronous execution}
\label{app:implementation_async}

\begin{figure}[H]
\centering
\includegraphics[width=.93\linewidth,trim=0 12bp 0 11bp,clip]{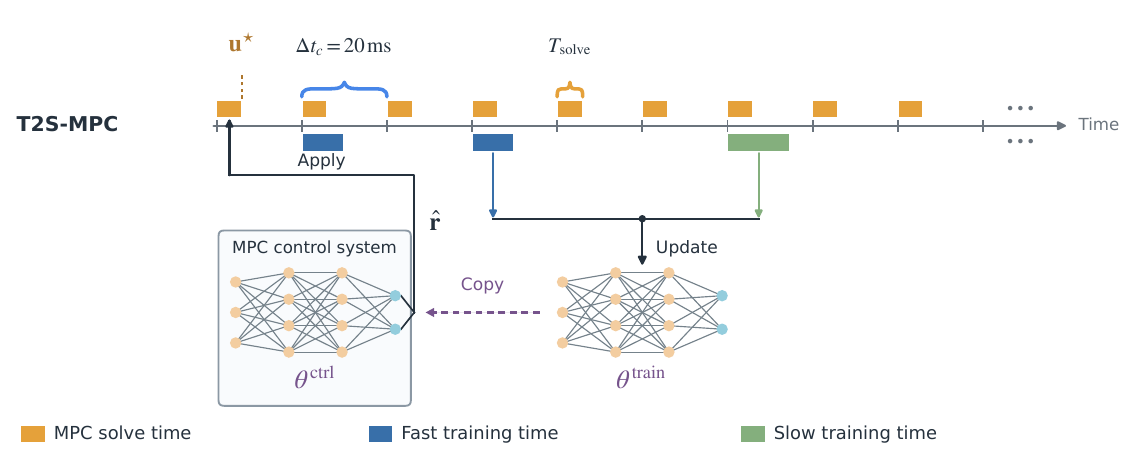}
\caption{Asynchronous execution of T2S-MPC.
MPC and online learning run in parallel.}
\label{fig:t2s_async_execution}
\end{figure}

L4CasADi~\citep{salzmann2024learning} embeds the neural network in the
CasADi computational graph used by MPC, allowing the solver to use updated
network parameters. If the control loop must update the network during an
MPC solve, the next solve must wait for the update to finish. T2S-MPC
extends this pipeline by keeping a separate copy of the network parameters,
$\theta^{\mathrm{train}}$, for training by backpropagation. The parameters
in the L4CasADi control pipeline, $\theta^{\mathrm{ctrl}}$, are updated
only by copying the trained weights between solves.
MPC uses the residual predicted by the control network to correct the nominal
dynamics and optimizes the control sequence using the corrected model.
Figure~\ref{fig:t2s_async_execution} illustrates this mechanism.

\begin{figure}[H]
\centering
\includegraphics[width=.93\linewidth,trim=0 12bp 0 11bp,clip]{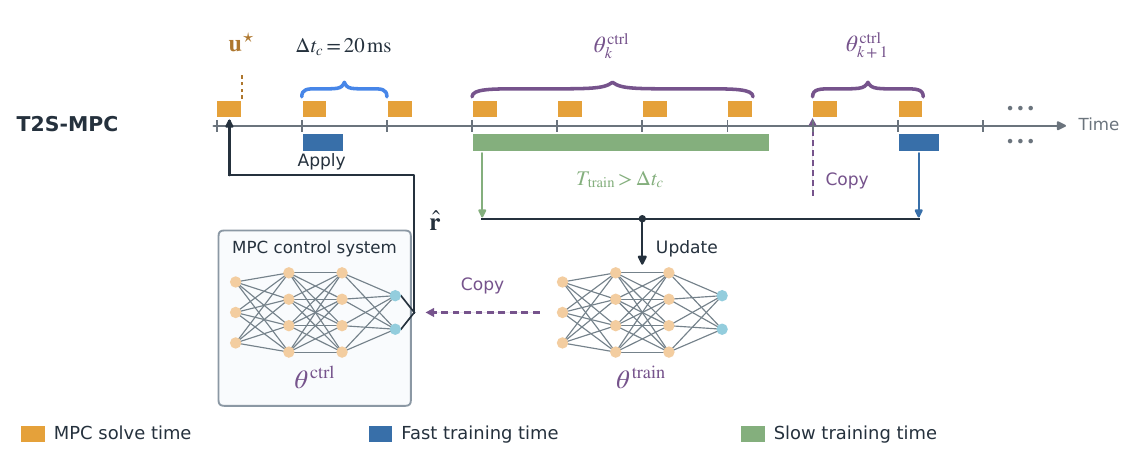}
\caption{Asynchronous execution when training spans multiple control periods.
MPC continues with $\theta^{\mathrm{ctrl}}_k$ and adopts
$\theta^{\mathrm{ctrl}}_{k+1}$ at the first planning boundary after training
finishes.}
\label{fig:t2s_async_execution_long_training}
\end{figure}

Figure~\ref{fig:t2s_async_execution_long_training} shows how control
continues when training extends past a control deadline. At each scheduled
planning instant, MPC solves with the current weights while training runs
in the background. It adopts the updated weights at the first planning
instant after training finishes.

\FloatBarrier
\section{Ablation Study}
\label{app:ablation}

\subsection{Time embedding and horizon prediction}

\begin{figure}[htbp]
\centering
\includegraphics[width=\linewidth]{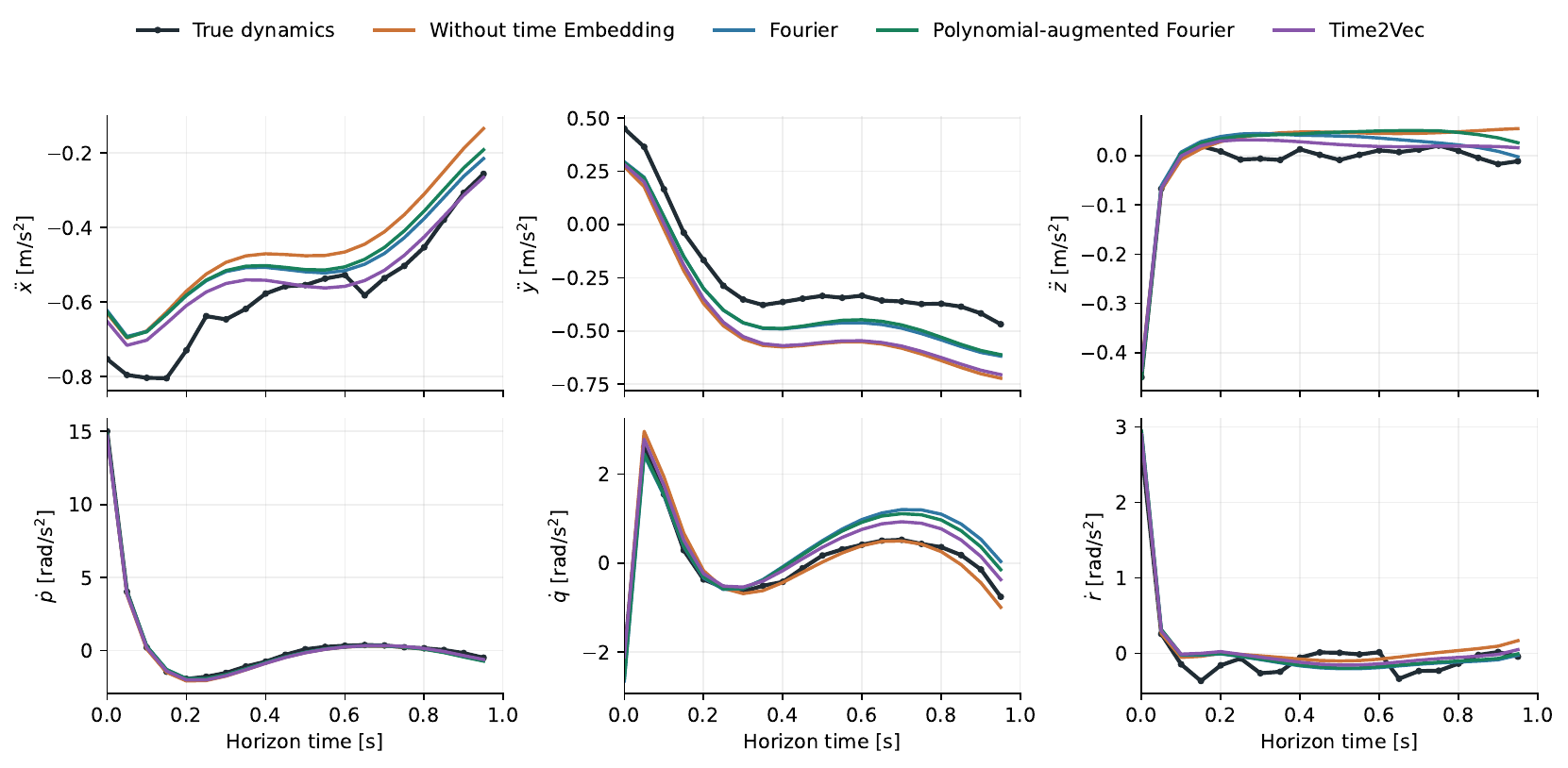}
\caption{Horizon predictions at $t=8$~s for the time-embedding ablations in
Table~\ref{tab:quad_time_tracking} using the same control sequence.
Black curves show the true dynamics.}
\label{fig:time_embedding_ablation}
\end{figure}

Figure~\ref{fig:time_embedding_ablation} shows that predictions with time
embedding are generally closer to the true dynamics across the prediction
horizon. The exception is $\dot{q}$, for which the model without time
embedding gives the closest prediction. We obtain the true dynamics
by evaluating the system ODE at each prediction node with the realized
wind disturbance. Under the same type of disturbance, the system exhibits
different dynamic behavior across dimensions, and the benefit of time
embedding varies accordingly.

\FloatBarrier

\FloatBarrier
\section{Quadrotor simulation details}
\label{app:quadrotor}

We provide additional details of the quadrotor model, reference trajectory,
wind disturbances, and sensing and actuation settings used in
Section~\ref{sec:quadrotor_simulations}.

\subsection{System model and reference trajectory}

We simulate a Crazyflie quadrotor in PyBullet using the three-dimensional
model provided by safe-control-gym \citep{yuan2022safe,coumans2016pybullet}.
The quadrotor has a mass of $0.027\,\mathrm{kg}$, an arm length of
$0.0397\,\mathrm{m}$, and principal moments of inertia
$(1.4,1.4,2.17)\times10^{-5}\,\mathrm{kg\,m^2}$.
The rigid-body state consists of world-frame position and velocity, ZYX Euler
angles, and body-frame angular velocity, as defined in
\eqref{eq:quadrotor_3d_state_input}. The four control inputs are commanded
rotor thrusts. The MPC prediction state consists of the 12-dimensional
rigid-body state and four motor states $a_i=\sqrt{f_i}$, yielding a
16-dimensional state. The motor states capture the first-order actuator
dynamics.

Physics and motor dynamics are simulated at $500\,\mathrm{Hz}$, while state
observations and MPC updates run at $50\,\mathrm{Hz}$
($\Delta t_c=0.02\,\mathrm{s}$). The prediction horizon is $1\,\mathrm{s}$,
discretized into $N=20$ intervals of $0.05\,\mathrm{s}$ each.

The quadrotor tracks a horizontal circle of radius $1\,\mathrm{m}$ at a
height of $1\,\mathrm{m}$, with a period of $8\,\mathrm{s}$. The desired
position and velocity are
\begin{equation}
\mathbf p_d(t)=
\begin{bmatrix}\cos(\omega t)&\sin(\omega t)&1\end{bmatrix}^{\!\top},
\qquad
\omega=\frac{2\pi}{8}\,\mathrm{rad/s},
\qquad \mathbf v_d(t)=\dot{\mathbf p}_d(t),
\label{eq:app_quad_circle}
\end{equation}
with positions in metres. The roll and pitch references are obtained from
the desired acceleration using a flatness-based attitude construction with
a fixed heading direction \citep{mellinger2011minimum}. The yaw reference
is set to zero, while the body-rate reference is computed from the time
derivative of the constructed rotation. The initial rigid-body state
matches the reference at $t=0$. The motors and nominal motor-state observer
are initialized using the hover command, $mg/4$ per rotor.

\subsection{Experimental setup}

\paragraph{Wind disturbances.}
We consider three scenarios: increasing mean wind speed, increasing turbulence
intensity, and their combination. The wind velocity at the vehicle centre is
$\mathbf w(t)=\boldsymbol\mu(t)+\mathbf w_D(t)$, where
$\boldsymbol\mu(t)$ is the mean wind and $\mathbf w_D(t)$ is the turbulent
component. The initial mean wind and turbulence-intensity vectors in world
coordinates are $\boldsymbol\mu_0=(0.75,0.20,0.10)\,\mathrm{m/s}$ and
$\boldsymbol\sigma_0=(0.175,0.125,0.075)\,\mathrm{m/s}$.
Table~\ref{tab:app_quad_wind} lists the prescribed values
$\boldsymbol\mu_1$ and $\boldsymbol\sigma_1$ at the end of the
$20\,\mathrm{s}$ simulation. The parameters evolve according to
\begin{equation}
\begin{aligned}
q(t)&=\min\{1,\max\{0,t/(20\,\mathrm{s})\}\},\qquad
s(t)=q(t)^2[3-2q(t)],\\
\boldsymbol\mu(t)&=\boldsymbol\mu_0+s(t)(\boldsymbol\mu_1-\boldsymbol\mu_0),\\
\boldsymbol\sigma(t)&=\boldsymbol\sigma_0+s(t)(\boldsymbol\sigma_1-\boldsymbol\sigma_0).
\end{aligned}
\label{eq:app_quad_wind_ramp}
\end{equation}

\begin{table}[tbp]
\centering
\caption{Prescribed wind parameters at the end of the $20\,\mathrm{s}$ simulation.}
\label{tab:app_quad_wind}
\begin{tabular}{lcc}
\toprule
Scenario & \makecell{Mean wind\\$\boldsymbol\mu_1$ [$\mathrm{m/s}$]}
& \makecell{Turbulence intensity\\$\boldsymbol\sigma_1$ [$\mathrm{m/s}$]}\\
\midrule
Mean Wind Speed Increase & $(1.50,0.40,0.20)$ & $(0.175,0.125,0.075)$\\
Turbulence-Intensity Increase & $(0.75,0.20,0.10)$ & $(0.350,0.250,0.150)$\\
Combined & $(1.50,0.40,0.20)$ & $(0.350,0.250,0.150)$\\
\bottomrule
\end{tabular}
\end{table}

Turbulence is generated by independent Dryden filters
\citep{madden2018dryden}. The turbulence length scales are
$(L_x,L_y,L_z)=(1,0.75,0.50)\,\mathrm{m}$, which characterize the spatial
extent of turbulent fluctuations. Together with the fixed advection speed
$V=1.5\,\mathrm{m/s}$, they determine the characteristic time scales
$L_x/V$, $L_y/V$, and $L_z/V$. We assign the longitudinal Dryden spectrum
to the world-frame $x$ component and the transverse spectra to the $y$ and
$z$ components, yielding first- and second-order shaping filters,
respectively. Their outputs are scaled by $\boldsymbol\sigma(t)$.
The filters are initialized at zero and integrated by explicit Euler
updates at $500\,\mathrm{Hz}$.

Spatial wind variation is modeled at the four rotor locations. Let
$R\in\mathrm{SO}(3)$ denote the rotation matrix from the body frame to the
world frame, and let $\mathbf r_i$ denote the body-frame position of rotor
$i$ relative to the vehicle centre. The local wind velocity is
\begin{equation}
\mathbf w_i(t)=\max\{0.25,1+\boldsymbol\gamma_w^\top R\mathbf r_i\}\,
\mathbf w(t),\qquad
\boldsymbol\gamma_w=(4,-4,0)^\top\,\mathrm{m^{-1}}.
\label{eq:app_quad_spatial_wind}
\end{equation}
The resulting body-frame aerodynamic force on rotor $i$ is
\begin{equation}
\begin{aligned}
\mathbf F_i^B&=-\Omega_iD\left[
R^\top(\mathbf v_W-\mathbf w_i)+\boldsymbol\omega_B\times\mathbf r_i
\right],\\
D&=10^{-7}\operatorname{diag}(9.1785,9.1785,10.311).
\end{aligned}
\label{eq:app_quad_rotor_drag}
\end{equation}
where $\Omega_i$ is the rotor angular speed in $\mathrm{rad/s}$,
$\mathbf v_W$ is the vehicle's world-frame velocity, and
$\boldsymbol\omega_B$ is its body-frame angular velocity.
The forces are applied at the rotor locations, producing both translational
and rotational disturbances.

\paragraph{Sim-to-real considerations.}
To account for sensing and actuation imperfections encountered in
real-world deployment, we include observation delay, correlated measurement
noise, motor lag, and thrust uncertainty. The parameters are summarized in
Table~\ref{tab:app_quad_interfaces}. State observations are corrupted by
independent stationary Gauss--Markov noise processes with correlation time
$0.10\,\mathrm{s}$. Noise is generated at $50\,\mathrm{Hz}$ and added before
the $20\,\mathrm{ms}$ observation delay.

\begin{table}[tbp]
\centering
\caption{Sensing and actuation parameters.}
\label{tab:app_quad_interfaces}
\begin{tabular}{lc}
\toprule
Parameter & Value\\
\midrule
Observation delay & $20\,\mathrm{ms}$\\
Position / velocity noise standard deviation & $0.01\,\mathrm{m}$ / $0.02\,\mathrm{m/s}$\\
Euler-angle / body-rate noise standard deviation & $0.01\,\mathrm{rad}$ / $0.02\,\mathrm{rad/s}$\\
Observation-noise correlation time & $0.10\,\mathrm{s}$\\
Motor time constant & $0.025\,\mathrm{s}$\\
Fixed per-rotor thrust gain & $\mathcal U(0.95,1.05)$\\
Relative thrust-noise standard deviation & $0.01$\\
Thrust-noise correlation time & $0.05\,\mathrm{s}$\\
\bottomrule
\end{tabular}
\end{table}

The motor states follow a first-order response to the square roots of the
commanded rotor thrusts, with a time constant of $25\,\mathrm{ms}$.
Commanded and applied thrusts are constrained by the rotor thrust limits.
Each rotor has a fixed thrust gain sampled uniformly from $[0.95,1.05]$
at the start of each trial. Applied thrust is additionally perturbed by
multiplicative Gauss--Markov noise with a standard deviation of $1\%$ and
a correlation time of $0.05\,\mathrm{s}$. The MPC prediction model and
motor-state observer incorporate the same motor lag, while gain mismatch
and thrust noise are applied to the simulated plant.

\paragraph{Evaluation.}
Control commands that exceed the $20\,\mathrm{ms}$ computation deadline
are discarded. Each trial is evaluated using average Euclidean position
errors and rotation-angle attitude errors from the true simulated state.
We report their mean and sample standard deviation across ten seeds, and
the mean and maximum computation time over all control intervals.

\FloatBarrier
\section{Go2 simulation details}
\label{app:go2}

We provide additional details of the Go2 model, locomotion task, payload
and terrain disturbances, and sensing and actuation settings used in
Section~\ref{sec:go2_simulations}.

\subsection{System model and control task}

We simulate a Unitree Go2 quadruped in MuJoCo \citep{todorov2012mujoco}.
The 12-dimensional MPC state consists of world-frame body position and
linear velocity, ZYX Euler angles, and body-frame angular velocity, as
defined in \eqref{eq:go2_state_input}. Body position is measured at the
floating-base origin. The 12 control inputs are the desired world-frame
ground-reaction forces at the front-left, front-right, rear-left, and
rear-right feet. A whole-body controller (WBC) converts the MPC body-motion
and force plans into joint commands.

Physics and joint-actuator dynamics are simulated at $1000\,\mathrm{Hz}$,
while WBC and MPC run at $500$ and $50\,\mathrm{Hz}$, respectively.
The nominal prediction horizon is $0.6\,\mathrm{s}$, with 20 shooting
intervals on a $30\,\mathrm{ms}$ grid. The first interval ends at the next
grid boundary. The robot uses a diagonal trot with a period of
$0.54\,\mathrm{s}$, a stance duty factor of $0.5$, and leg phase offsets
$(0,0.5,0.5,0)$ in the foot ordering above. The swing-foot apex height is
$0.07\,\mathrm{m}$. All methods use a fixed MPC friction-cone coefficient
of $0.5$.

The robot tracks a forward speed of $0.5\,\mathrm{m/s}$ and a body height
of $0.30\,\mathrm{m}$ while maintaining its initial lateral position and
heading. An outer feedback loop generates lateral-velocity and yaw-rate
commands with proportional gains of $1\,\mathrm{s^{-1}}$ and
$3\,\mathrm{s^{-1}}$, respectively. The body-frame velocity and yaw-rate
commands are filtered at $100\,\mathrm{Hz}$, using weights of $0.1$ on the
new command and $0.9$ on the previous filtered command. Position references
are generated along the prediction horizon from these commands.
The WBC combines feedforward torque with joint feedback, using proportional
and derivative gains of 10 and 1. The hip, thigh, and calf torque limits
are $23.7$, $23.7$, and $45\,\mathrm{N\,m}$ per leg. The robot is
initialized in a standing pose with zero generalized velocity, followed
by $20\,\mathrm{ms}$ of standing control before the locomotion task begins.

\subsection{Experimental setup}

Table~\ref{tab:app_go2_scenarios} summarizes the three scenarios, each
simulated for $60\,\mathrm{s}$. For each random seed, all four methods
share the same initial state, payload configuration, and terrain fields.

\begin{table}[tbp]
\centering
\caption{Payload and terrain settings in the three Go2 scenarios.}
\label{tab:app_go2_scenarios}
\begin{tabular}{lll}
\toprule
Scenario & Payload & Terrain friction\\
\midrule
Liquid Drain & Draining liquid, $4\to2\,\mathrm{kg}$ & Fixed\\
Varying Friction & Rigid payload, $4\,\mathrm{kg}$ & Spatially varying\\
Combined & Draining liquid, $4\to2\,\mathrm{kg}$ & Spatially varying\\
\bottomrule
\end{tabular}
\end{table}

\paragraph{Payload disturbances.}
The liquid container has dimensions $0.20\times0.20\times0.12\,\mathrm{m}$,
a mass of $0.60\,\mathrm{kg}$, and a mounting position of
$(0,0,0.14)\,\mathrm{m}$ in the trunk frame. The liquid density is
$1000\,\mathrm{kg/m^3}$. Between $5$ and $45\,\mathrm{s}$, the fill depth
decreases from $0.085$ to $0.035\,\mathrm{m}$, reducing the total payload
mass, including the container, from $4$ to $2\,\mathrm{kg}$.
The liquid depth $h(t)$ follows a smooth drain schedule with normalized
phase $\alpha(t)$:
\begin{equation}
\begin{aligned}
\alpha(t)&=\min\left\{1,\max\left\{0,
\frac{t-5\,\mathrm{s}}{40\,\mathrm{s}}\right\}\right\},\\
h(t)&=\left[0.085-0.050\,\alpha(t)^2\bigl(3-2\alpha(t)\bigr)\right]\,\mathrm{m}.
\end{aligned}
\label{eq:go2_drain_schedule}
\end{equation}

Liquid sloshing is represented by an equivalent mass--spring--damper
model \citep{abramson1966dynamic}. Let $m_\ell$ denote the total liquid
mass, $m_s$ the sloshing modal mass, and $\omega_s$ its natural frequency.
For tank length $L=0.20\,\mathrm{m}$, liquid density
$\rho=1000\,\mathrm{kg/m^3}$, and fill depth $h$, these quantities are
\begin{equation}
\begin{aligned}
m_\ell&=\rho L^2h,\qquad
\omega_s^2=\frac{g\pi}{L}\tanh\!\left(\frac{\pi h}{L}\right),\\
m_s&=m_\ell\frac{8}{\pi^3}\frac{\tanh(\pi h/L)}{h/L},\qquad
k_s=m_s\omega_s^2,\qquad d_s=2\zeta m_s\omega_s,
\end{aligned}
\label{eq:go2_slosh_parameters}
\end{equation}
where $k_s$ and $d_s$ are the spring stiffness and damping coefficient,
$g=9.81\,\mathrm{m/s^2}$, and the damping ratio is $\zeta=0.05$.
The modal mass moves in both horizontal directions, with displacement
limited to $\pm0.07\,\mathrm{m}$ per axis. The remaining liquid mass
$m_\ell-m_s$ is rigidly attached to the container. Initial modal
displacements are sampled independently and uniformly from
$[-0.003,0.003]\,\mathrm{m}$, with zero initial velocity.
Mass, inertia, stiffness, and damping evolve with the liquid depth.
The Varying Friction scenario uses a rigid $4\,\mathrm{kg}$ payload mounted
at $(0,0,0.13)\,\mathrm{m}$ in the trunk frame, with principal moments of
inertia $(0.00234,0.00304,0.00414)\,\mathrm{kg\,m^2}$ about its centre of mass.

\paragraph{Terrain friction.}
Let $\mu_s$, $\mu_t$, and $\mu_r$ denote the sliding, torsional, and rolling
friction coefficients, respectively. The Liquid Drain scenario uses
$(\mu_s,\mu_t,\mu_r)=(0.8,0.02\,\mathrm{m},0.01\,\mathrm{m})$.
In the Varying Friction and Combined scenarios, the coefficients vary with
forward position $x$ and are evaluated at each foot--ground contact.

Sliding friction is generated from a zero-mean, unit-variance Gaussian
field sampled at nodes spaced by $0.20\,\mathrm{m}$. The correlation
between nodes at positions $x_i$ and $x_j$ is
$K_{ij}=\exp[-((x_i-x_j)/(1\,\mathrm{m}))^2]$.
A Gaussian-copula transformation maps the node values to a truncated
normal distribution with location parameter $0.35$, scale parameter
$0.10$, and bounds $[0.50,0.80]$. Linear interpolation of the transformed
values defines $\mu_s(x)$.

Torsional friction uses an independent Gaussian field with the same node
spacing and correlation. Let $g_t(x)$ denote its linearly interpolated
values. The torsional coefficient is
\begin{equation}
\mu_t(x)=\left[0.02+0.005\tanh(g_t(x))\right]\,\mathrm{m}.
\label{eq:go2_torsional_field}
\end{equation}
Rolling friction alternates between regions whose lengths are sampled
uniformly from $[3.8,4.2]\,\mathrm{m}$ and $[0.04,0.06]\,\mathrm{m}$.
Their coefficients are sampled uniformly from $[0.009,0.010]\,\mathrm{m}$
and $[0.001,0.002]\,\mathrm{m}$, respectively. The alternating regions
begin at $x=0.5\,\mathrm{m}$; the preceding region has
$\mu_r=0.010\,\mathrm{m}$. This field uses a spatial resolution of
$0.02\,\mathrm{m}$.

\paragraph{Sim-to-real considerations.}
To account for sensing and actuation imperfections encountered in
real-world deployment, we include delayed and noisy state estimates,
joint-torque lag, gain mismatch, and torque saturation. The parameters
are summarized in Table~\ref{tab:go2_observation_actuator}.
Position, linear velocity, and body angular velocity are corrupted by
independent stationary Gauss--Markov noise processes. Attitude is perturbed
by a world-frame rotation vector following the same noise model.
Noise is generated at $50\,\mathrm{Hz}$ and added before the
$20\,\mathrm{ms}$ MPC observation delay. Joint positions and velocities
are retained at the same measurement timestamp, and MPC foot kinematics
are computed from these observations. The WBC uses current, unperturbed
proprioceptive measurements at $500\,\mathrm{Hz}$.

\begin{table}[tbp]
\centering
\caption{Go2 sensing and actuation parameters.}
\label{tab:go2_observation_actuator}
\begin{tabular}{lc}
\toprule
Parameter & Value\\
\midrule
MPC observation delay & $20\,\mathrm{ms}$\\
Position / velocity noise standard deviation & $0.01\,\mathrm{m}$ / $0.02\,\mathrm{m/s}$\\
Rotation-vector / body-rate noise standard deviation & $0.01\,\mathrm{rad}$ / $0.02\,\mathrm{rad/s}$\\
Observation-noise correlation time & $0.10\,\mathrm{s}$\\
Joint-torque time constant & $0.005\,\mathrm{s}$\\
Fixed per-joint torque gain & $\mathcal U(0.97,1.03)$\\
\bottomrule
\end{tabular}
\end{table}

Each joint torque follows its gain-scaled, saturated command through a
first-order response with a time constant of $5\,\mathrm{ms}$, updated at
$1000\,\mathrm{Hz}$. The per-joint gains are sampled independently and
uniformly from $[0.97,1.03]$ at the start of each trial and remain fixed.
Applied torques are constrained by the joint limits given above.
For each seed, all four methods use the same observation-noise realization
and actuator gains.

\paragraph{Evaluation.}
Control commands that exceed the $20\,\mathrm{ms}$ computation deadline
are discarded. A trial terminates if the true body height falls below
$0.12\,\mathrm{m}$, absolute roll or pitch exceeds $1\,\mathrm{rad}$,
or the state becomes nonfinite. Completion requires reaching
$60\,\mathrm{s}$.
Forward-velocity and body-height RMSEs are computed relative to
$0.5\,\mathrm{m/s}$ and $0.30\,\mathrm{m}$ using the true simulated state
over each trial's recorded duration, including truncated trajectories
from failed trials. Table~\ref{tab:go2_results} reports the mean and sample
standard deviation of the ten per-trial RMSEs, together with the number
of completed trials. STGP-MPC errors are omitted for Varying Friction,
where no trial completes. Mean and maximum end-to-end computation times
are calculated over all control jobs, including those from failed trials.

\FloatBarrier
\section{Controller implementation details}
\label{app:implementation}

This appendix specifies the controller variants used for the simulation
results. Within each robot benchmark, the four methods share the nominal
plant model, tracking objective, reference generator, and admissible inputs.
Nominal MPC sets the learned correction to zero. SSI-MPC, STGP-MPC, and
T2S-MPC add corrections in six acceleration channels for the quadrotor and
six generalized-force channels for Go2. The learning implementations and
their numerical integration interfaces are specified separately below.

\subsection{Optimal-control problems and numerical solution}
\label{app:implementation_ocp}

Both systems use direct multiple shooting in acados, one SQP-RTI iteration
per control update, a Gauss--Newton Hessian approximation, and HPIPM for the
resulting quadratic program. The initial shooting state is fixed to the
available controller state. The objective in Eq.~\eqref{eq:mpc_objective}
uses quadratic tracking penalties. Suppressing the conditioning on $t_i$,
define the state and input errors as
$\mathbf{e}^x_k=\mathbf{x}_k-\mathbf{x}^{\mathrm{ref}}_k$ and
$\mathbf{e}^u_k=\mathbf{u}_k-\mathbf{u}^{\mathrm{ref}}_k$. The objective is
\begin{equation}
J=\sum_{k=0}^{N-1}\left[(\mathbf{e}^x_k)^\top Q_k\mathbf{e}^x_k+(\mathbf{e}^u_k)^\top R_k\mathbf{e}^u_k\right]+(\mathbf{e}^x_N)^\top Q\mathbf{e}^x_N,
\label{eq:implementation_tracking_cost}
\end{equation}
where $Q_k$ and $R_k$ are the discrete stage weights, with acados's
time-step scaling absorbed into them. For a nominal shooting interval
$\delta t$, $Q_k=\delta t\,Q$ and $R_k=\delta t\,R$, except for
Go2's initial-state and first-interval adjustments
specified below. The quadrotor input reference is the nominal hover thrust;
the Go2 force reference is specified below. The unscaled state weights
supplied to acados are diagonal, with entries in the state orders of
Eqs.~\eqref{eq:quadrotor_3d_state_input} and
\eqref{eq:go2_state_input}:
\begin{align*}
\operatorname{diag}(Q_{\mathrm{quad}})
 &= [10,1,10,1,15,2,4,4,1,0.2,0.2,0.1,
       10^{-6},10^{-6},10^{-6},10^{-6}],\\
\operatorname{diag}(Q_{\mathrm{Go2}})
 &= [12.5,12.5,12.5,0.5,0.5,2.5,0.2,0.2,0.4,0.1,0.1,0.4].
\end{align*}
The unscaled input weights are $R_{\mathrm{quad}}=0.05I_4$ and
$R_{\mathrm{Go2}}=5\times10^{-5}I_{12}$; the terminal state penalty is $Q$.
The quadrotor's last four states are nominal motor amplitudes, whose squares
are thrusts. Their small weights regularize the prediction without requiring
the motors to remain at hover thrust. Each rotor thrust command is bounded
between approximately $0.0282$ and $0.148$~N, following the actuator limits
of the safe-control-gym Crazyflie model.
No additional bounds on predicted states are imposed.

The quadrotor has 20 shooting intervals of 50~ms over 1~s and uses explicit
Runge--Kutta integration. Nominal MPC, SSI-MPC, and T2S-MPC use full
condensing. STGP-MPC uses the residual-learning interface of l4acados with
partial condensing, three four-stage Runge--Kutta integration steps per
shooting interval, a Levenberg--Marquardt parameter of $0.1$, and a solver
tolerance of $10^{-4}$. Its GP mean is an additive discrete correction:
$x_{k+1}=F_{\mathrm{nom}}(x_k,u_k)+B\mu_k$, where $B$ places
$0.05I_6$ in the translational-velocity and body-rate rows. The other learned
quadrotor models insert their residuals in the continuous acceleration
equations before integration.

Go2 uses 20 forward-Euler shooting intervals on a 30~ms grid. The first
interval ends at the next grid boundary and has length 10, 20, or 30~ms
at the 50~Hz control updates; the remaining 19 intervals are 30~ms each.
The nominal horizon is 0.6~s. Its first input and first predicted
state penalties are scaled by the ratio of this interval to 30~ms, and the
fixed initial state is not penalized. Thus, with $\alpha$ denoting this ratio,
$Q_0=0$, $Q_1=\alpha\delta t\,Q$, and $R_0=\alpha\delta t\,R$ in
Eq.~\eqref{eq:implementation_tracking_cost}. Partial condensing reduces the QP to
five blocks; HPIPM uses its robust mode with at most 100 iterations and
Levenberg--Marquardt regularization $10^{-6}$. For a stance foot,
$10\leq f_z\leq150$~N and $|f_x|,|f_y|\leq0.5f_z$;
all three forces are zero for a swing foot. The dynamics retain the nominal
mass of $16.086$~kg, while the force-cost reference distributes
$13.3\times9.81$~N among stance feet. Neither mass is updated from the
simulator's changing payload. Contact schedules and kinematic foot-lever
parameters are supplied to the same OCP for all four methods. A shifted
previous solution provides the warm start; contact-dependent force bounds
are refreshed before solving.

\subsection{Residual inputs and observed-transition targets}
\label{app:implementation_targets}

Learning uses completed transitions whose two endpoint measurements have
arrived, together with the source-aligned command history. True aerodynamic
forces, contact forces, liquid states, actuator gains, and actuator noise
are not provided as regression targets. For the quadrotor, the motor states
are propagated by a nominal actuator observer from sent commands. T2S-MPC
and STGP-MPC use the six selected components of
$(x_{i+1}^{\mathrm{obs}}-F_{\mathrm{nom},i})/\Delta t_c$,
where $F_{\mathrm{nom},i}$ is an RK4 rollout through the ten 2~ms command
segments in the completed 20~ms interval. The input command associated with
this transition is the arithmetic mean $\bar u_i=\frac{1}{10}\sum_{j=1}^{10}u_j$
of the ten sent thrust commands. The nominal rollout still uses the complete
command sequence rather than this average.

For Go2, let $v_g=[v_W^\top,\omega_B^\top]^\top$ and write the nominal
acceleration equation as $M(x)\dot v_g=J(x,\ell)u-h(x)$, where $\ell$
contains the measured boundary foot levers. T2S-MPC and STGP-MPC use
\[
 y_i=M(x_i)\frac{v_{g,i+1}^{\mathrm{obs}}-v_{g,i}^{\mathrm{obs}}}
                         {\Delta t_c}
       +h(x_i)-J(x_i,\ell_i)\bar u_i .
\]
Here $\bar u_i$ is the interval mean of the desired ground-reaction forces
actually dispatched to the low-level controller, including command changes.
The recorded 12-vector is used without applying an additional contact mask.
It is not the final command of the interval or the simulator's realized
contact force. Go2 admits only intervals with an unchanged gait contact
mask. Source timestamps, rather than arrival timestamps, determine the time
features in training. SSI's discrete prediction losses are described
separately below.

\begin{table}[t]
\centering
\caption{Fixed learning settings for the reported simulations. Output scales
multiply the normalized prediction to recover physical units. Update
intervals count 50~Hz control cycles and remain subject to data readiness and
worker availability.}
\label{tab:implementation_settings}
\small
\setlength{\tabcolsep}{4pt}
\begin{tabularx}{\linewidth}{@{}lXX@{}}
\toprule
Setting & Quadrotor & Go2 \\
\midrule
T2S physical input & 16 states + 4 commands & 12 states + 12 commands \\
Time embedding & 16 entries (8 frequencies) & 32 entries (16 frequencies) \\
MLP dimensions & $36$--$64$--$64$--$6$ & $56$--$64$--$64$--$6$ \\
Output scales & $(1,1,1,1,1,1)$ & $(40,40,40,4,4,4)$ \\
Fast / slow intervals & $2$ / $50$ cycles & $3$ / $50$ cycles \\
Fast / slow batch sizes & $4$ / $64$ & $4$ / $64$ \\
Fast / slow epochs & $5$ / $20$ & $5$ / $20$ \\
Fast / slow Adam rates & $10^{-3}$ / $10^{-3}$ & $2\times10^{-4}$ / $2\times10^{-4}$ \\
Recent / historical capacity & $50$ / $50$ & $50$ / $50$ \\
Slow-batch composition & $32$ recent + $32$ historical & $32$ recent + $32$ historical \\
SSI feature dimension / count & $14$ / $50$ & $15$ / $50$ \\
SSI learning rate & $0.25$ & $3\times10^{-4}$ \\
STGP spatial dimension & $13$ & $15$ \\
STGP inducing points & $80$ & $80$ \\
Spatial / temporal lengthscale & $1.5$ / $5$~s & $1.5$ / $5$~s \\
GP output variances & $(1,1,1,4,4,4)$ & $(1,1,1,4,4,4)$ \\
GP observation-noise variance & $0.36$ per output & $0.36$ per normalized output \\
\bottomrule
\end{tabularx}
\end{table}

\subsection{Learning models and online updates}
\label{app:implementation_learning}

\paragraph{T2S-MPC.}
\label{app:implementation_t2s}

The physical state and command enter the MLP in their original coordinates
and units, without input standardization. The two hidden layers have ReLU
activations; the output layer is linear and has no clipping or saturating
activation. Its weights and biases are initialized to zero, so the initial
correction vanishes. Hidden-layer initialization uses the trial seed.
Time is measured in seconds, with frequencies $\omega_q=\pi/q$ as in
Eq.~\eqref{eq:time_frequencies}. Go2's targets are divided componentwise by
the output scales in Table~\ref{tab:implementation_settings}; the quadrotor
targets are physical accelerations. Training uses mean squared error and
separate Adam optimizers for the output layer and the two hidden layers.
During a fast update only the output layer is trainable; during a slow
update only the hidden layers are trainable. If both are due, the worker
performs the fast update first. Each epoch processes the entire submitted
batch, with optimizer states retained between jobs.

The recent FIFO and historical reservoir are disjoint. Only samples evicted
from the 50-entry FIFO enter the reservoir stream. Reservoir sampling gives
each of the $n$ evicted samples inclusion probability $\min(1,50/n)$.
Fast batches take the newest four samples; slow batches sample 32 distinct
entries from each pool without replacement. Slow learning therefore waits
until both pools contain enough data. These requirements concern accepted
transitions, whereas the update schedule counts control cycles.

At each MPC update, the active neural model and its first derivatives are
evaluated at all shooting-node expansion points. L4CasADi supplies the
stage-wise affine residual approximation~\citep{salzmann2023real,salzmann2024learning};
the weights remain fixed throughout that solve. Each node receives its own
future-time embedding. The nonlinear nominal dynamics are retained.

\paragraph{Baselines.}
\label{app:implementation_ssi}
\label{app:implementation_stgp}
SSI-MPC~\citep{zhou2025simultaneous} uses 50 fixed cosine random features,
scaled by $1/\sqrt{50}$, and learns six-output linear coefficients initialized
to zero. Feature frequencies are sampled from $\mathcal N(0,0.01^2)$ and
phases from $\mathcal U[0,2\pi)$. Quadrotor features comprise a scalar-first
orientation quaternion, world velocity, body rate, and commands normalized
by maximum thrust. Go2 features comprise Euler angles, world velocity,
body rate, and the nominal contact wrench $J(x,\ell)u/100$.
Both implementations form predicted-minus-observed velocity/body-rate
errors from an RK4 rollout of the recorded command sequence and divide
them by the $20\,\mathrm{ms}$ control period. The quadrotor applies
outer-product updates with features evaluated at the initial state and
averaged over command durations; Go2 differentiates the squared error norm
through the RK4 rollout. Learning rates are given in
Table~\ref{tab:implementation_settings}.

STGP-MPC~\citep{bartels2026spatiotemporal} uses six independent Gaussian
processes with a product of spatial squared-exponential and temporal
Mat\'ern-$3/2$ kernels. The kernel parameters in
Table~\ref{tab:implementation_settings} remain fixed, as do 80 Sobol
inducing sites on $[-1,1]^{13}$ for the quadrotor and $[-1,1]^{15}$ for Go2.
Quadrotor features are world velocity, Euler angles, body rates, and motor
amplitudes. The first three groups are divided by $25/3$~m/s,
$(85\pi/180,85\pi/180,\pi)$~rad, and $25\pi/9$~rad/s, respectively;
motor amplitudes are centered at their admissible midpoint and divided by
the half-range. Go2 uses SSI's features, centers the vertical-force feature
at $1.5$, and divides componentwise by
$(0.5,0.5,3.14,1,1,0.5,2,2,2,1,1,2,0.2,0.2,0.2)$, with output scaling as
listed in Table~\ref{tab:implementation_settings}. Each available transition
updates the inducing posterior through Kalman filtering. Horizon queries
propagate this posterior to future times and supply the mean and spatial
Jacobian to MPC.

\end{document}